%% file: main.tex
\documentclass[sigconf,nonacm]{acmart}

\usepackage{graphicx}
\usepackage{tikz}
\usetikzlibrary{arrows.meta,positioning,calc,fit}
\usepackage{fontawesome5}
\newcommand{\icT}{\textcolor{orange!85!red}{\faFire}}
\newcommand{\icF}{\textcolor{cyan!55!blue}{\faSnowflake}}
\newcommand{\icS}{\textcolor{violet!75!blue}{\faBolt}}
\newcommand{\icV}{\textcolor{black!70}{\faEye}}
\newcommand{\icA}{\textcolor{black!70}{\faVolumeUp}}
\usepackage{pgfplots}
\pgfplotsset{compat=1.17}
\usepackage{multirow}
\usepackage{enumitem}
\usepackage{float}
\usepackage{longtable}

\newcommand{\modelnano}{\texttt{jina-\allowbreak embeddings-\allowbreak v5.1-\allowbreak omni-\allowbreak nano}}
\newcommand{\modelsmall}{\texttt{jina-\allowbreak embeddings-\allowbreak v5.1-\allowbreak omni-\allowbreak small}}
\newcommand{\predsmall}{\texttt{jina-\allowbreak embeddings-\allowbreak v5-\allowbreak omni-\allowbreak small}}
\newcommand{\prednano}{\texttt{jina-\allowbreak embeddings-\allowbreak v5-\allowbreak omni-\allowbreak nano}}

\renewcommand\footnotetextcopyrightpermission[1]{}

\begin{document}

\title[jina-embeddings-v5.1-omni]{jina-embeddings-v5.1-omni:\texorpdfstring{\\}{ }Improving Embeddings Across Tasks and Modalities}

\author{Florian~H\"onicke, Saba~Sturua, Quentin~Herreros, Michael~G\"unther, Andreas~Koukounas, Georgios~Mastrapas, Mohammad~Kalim~Akram, Maximilian~Werk, Han~Xiao}
\affiliation{\institution{Jina by Elastic}\country{}}
\email{research@jina.ai}
\renewcommand{\shortauthors}{H\"onicke et al.}

\begin{abstract}
We introduce \modelnano{} (0.95B parameters) and \modelsmall{} (1.56B), two omni-modal embedding models for text, image, documents, video and audio. We evaluate both models on five benchmarks spanning text, image, audio, video and mixed modalities (MTEB Multilingual v2, MIEB, MAEB, MVEB and MMEB-V3). We extend \texttt{jina-\allowbreak embeddings-\allowbreak v5-\allowbreak omni} through staged continued training while mitigating forgetting of existing capabilities. Whereas \texttt{v5-omni} trains only modality projectors, we further train the projectors, introduce LoRA adapters into the vision and audio encoders, and adapt the text task LoRAs. Document-selective self-distillation preserves visual document retrieval, and supervised and label-anchored contrastive losses improve classification. We also expand the scale and diversity of the multimodal training data. Relative to \texttt{v5-omni}, the five-benchmark mean increases by 5.3 points on \modelnano{} and 3.3 points on \modelsmall{}, led by video (+12.0 and +8.4), while multilingual text and visual document retrieval performance are maintained. Merging the task adapters retains the exact model architecture of \texttt{v5-omni}, and the embeddings support Matryoshka truncation and low-bit quantization.
\end{abstract}


\maketitle
\pagestyle{plain}

\begin{figure}[!p]
\centering
\includegraphics[width=\columnwidth]{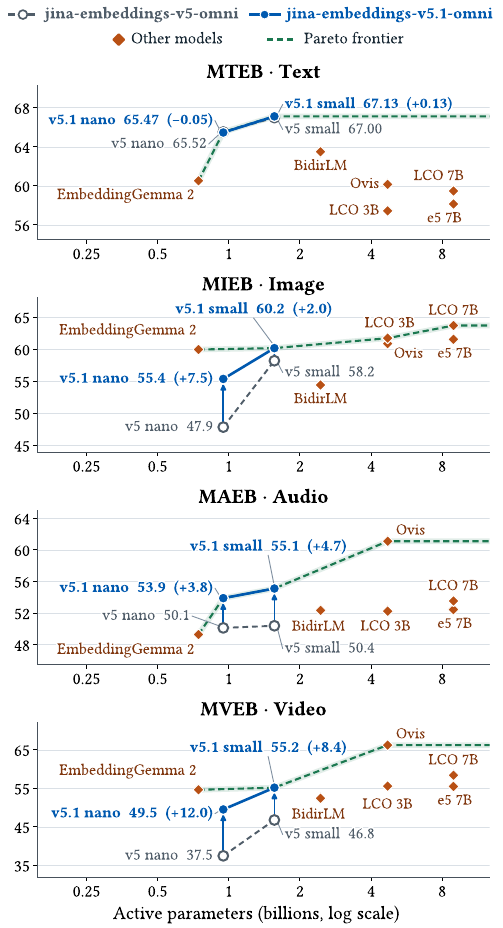}
\caption{Mean task score by model size. Signed values show the change from \texttt{v5-omni} to \texttt{v5.1-omni} at each size. The dashed green line connects the Pareto-optimal models in Table~\ref{tab:main} that support all four modalities.}
\label{fig:headline}
\Description{Four plots of mean task score against active parameters on multilingual MTEB, MIEB, MAEB and MVEB.}
\end{figure}

%=====================================================================
\section{Introduction}
%=====================================================================

High-quality, diverse, openly available training data for embedding models is abundant across languages and tasks for text, and substantially scarcer and narrower for images, audio and video~\cite{dataprovenance2025,gme,megapairs}. \texttt{jina-\allowbreak embeddings-\allowbreak v5-\allowbreak omni}~\cite{jinav5omni} exploits this asymmetry through GELATO (Geometry-preserving Embeddings via Locked Aligned Towers). It uses \texttt{jina-\allowbreak embeddings-\allowbreak v5-\allowbreak text}~\cite{jinav5text} as a frozen teacher, whose four LoRA adapters~\cite{lora} encode task-specific low-rank updates to the text backbone. The pretrained vision encoder (processing images and video) and audio encoder also remain frozen. GELATO trains only the lightweight modality projectors that connect these encoders to the text backbone. Because capable unimodal and text-embedding encoders already share compatible semantic structure, lightweight projectors align them in far fewer paired examples and training steps than end-to-end training~\cite{vouitsis2024fusemix,zhang2025sail}, while keeping multilingual text representations unchanged without retraining on text corpora~\cite{lin2024vila}.

While \texttt{v5-omni} achieves strong performance on multilingual text benchmarks and visual document retrieval, it exhibits substantial performance gaps across non-document image, video, audio and non-retrieval tasks. To tighten these gaps while mitigating forgetting of existing capabilities, we initialise from \prednano{} and \predsmall{} with all shared base weights frozen and (after Phase~0 training-speed optimisation) train task adapters for retrieval, text matching, clustering and classification. For each of the four tasks, we first train the vision and audio projectors in parallel (Phase~1). We then introduce LoRA adapters into the corresponding encoders and continue training each branch separately (Phase~2). Finally, we combine both branches and jointly train them with the task-specific text LoRA (Phase~3). These three phases consist of five continued-training stages per task and 20 in total (Figure~\ref{fig:graph}). An automated research harness uses fast proxy benchmarks to tune each stage on \prednano{} and retains a stage to initialise the next only if it passes a proxy acceptance check, before scaling hardware allocation and transferring the resulting configuration to \predsmall{} (Section~\ref{sec:proxy}). With shared base weights frozen, the four trained adapters combine after Phase~3 into one model per size: \modelnano{} (0.95B) and \modelsmall{} (1.56B). Merging the active LoRAs at inference retains the exact architecture and parameter counts of \texttt{v5-omni} (Section~\ref{sec:arch}).

Unregularised fine-tuning beyond the projectors can distort pretrained representations and induce catastrophic forgetting~\cite{finetunedistort,lwf}. Preserving visual document retrieval is particularly important because enterprise search and retrieval-augmented generation operate directly on visually rich pages, tables, charts and slides without OCR pipelines~\cite{vidore,vidorev2,dse}. When adapting the retrieval vision branch on photographs and video, we therefore apply document-selective self-distillation towards the frozen \texttt{v5-omni} checkpoint to preserve visual document representations (preventing a 5.0-point proxy and 2.2-point full VisDoc drop in our ablation, Table~\ref{tab:anchor}).

We evaluate both models on MTEB(\allowbreak Multilingual, v2)~\cite{mteb,mmteb}, MIEB~\cite{mieb}, MAEB~\cite{maeb}, MVEB~\cite{mveb} and MMEB-V3~\cite{mmebv3} (Section~\ref{sec:protocol}). \modelnano{} improves by 3.2 to 12.0 points across the four multimodal benchmarks (+5.3 five-benchmark mean) and \modelsmall{} by 1.2 to 8.4 points (+3.3 mean, Table~\ref{tab:main}), while preserving MTEB and VisDoc performance.

In summary, this report makes four contributions:
\begin{itemize}[leftmargin=*]
\item We release two \textbf{open-weight omni-modal models}, \href{https://huggingface.co/jinaai/jina-embeddings-v5.1-omni-nano}{\modelnano{}} (0.95B) and \href{https://huggingface.co/jinaai/jina-embeddings-v5.1-omni-small}{\modelsmall{}} (1.56B), under the CC~BY-NC~4.0 licence. Each model includes four task adapters and improves over its predecessor on all four multimodal benchmarks (Table~\ref{tab:main}, Section~\ref{sec:eval}).
\item We describe a \textbf{staged continued-training recipe} across three phases consisting of 20 stages. We train vision and audio branches independently before merging them. For these 20 stages, we transfer the data mixtures, objectives and hyperparameters tuned on \texttt{nano} to \texttt{small} without additional search (Section~\ref{sec:training}).
\item Our \textbf{empirical analyses} examine how gains at each stage vary across tasks, modalities and model sizes. We also measure how Matryoshka truncation and low-bit quantization affect retrieval performance (Section~\ref{sec:eval}).
\item We evaluate \textbf{task-specific training objectives} through \textbf{controlled ablations}. We show how document-selective self-distillation preserves visual document retrieval while retaining gains on other visual tasks, and how supervised and label-anchored contrastive losses complement each other in classification (Section~\ref{sec:ablation}).
\end{itemize}

%=====================================================================
\section{Related Work}
%=====================================================================

Contrastive dual-tower models such as CLIP~\cite{clip} and SigLIP~2~\cite{siglip2} align separate image and text encoders in a shared vector space, extended to audio~\cite{audioclip,clap}, video~\cite{clip4clip} and six or more modalities~\cite{imagebind,languagebind}. A second paradigm projects modality-specific features into sequences of tokens that a shared language backbone processes to produce the final embeddings. Most systems adapt multi-billion-parameter generative multimodal language models for visual retrieval~\cite{vidore,mmeb,jinav4,gme,qwen3vlembedding,nemotron35} or omni-modal tasks~\cite{mmebv2,omniembednemotron,lcoembedding,ovisembedding}, whereas a more compact design attaches pretrained encoders via lightweight projectors to a bidirectional text-embedding backbone, as in \texttt{jina-embeddings-v5-omni}~\cite{jinav5omni}, EmbeddingGemma~2~\cite{embeddinggemma2} and VISTA~\cite{vista}. Among these, \texttt{jina-embeddings-v5-omni} trains only the projectors while keeping \texttt{v5-text}~\cite{jinav5text} with its task LoRAs~\cite{lora} and the vision and Qwen2.5-Omni audio~\cite{qwen25omni,whisper} encoders frozen.

Jointly fine-tuning pretrained towers with randomly initialised heads distorts pretrained features~\cite{finetunedistort}. Gradual unfreezing~\cite{ulmfit}, linear probing before fine-tuning~\cite{finetunedistort} and projector-first alignment~\cite{llava,embeddinggemma2,vista} mitigate this distortion, while continual-learning regularisers constrain drift in output space via Learning without Forgetting (LwF)~\cite{lwf} or in weight space via linear interpolation (WiSE-FT)~\cite{wiseft} and multi-seed weight averaging~\cite{modelsoups}. Beyond preserving pretrained representations, task-specific adaptation benefits from targeted multimodal supervision. For visual text matching, PIXEL~\cite{pixel} renders text across scripts as images, MIEB~\cite{mieb} benchmarks visual semantic textual similarity, and cross-lingual distillation~\cite{sbertdistill} aligns student vectors to a frozen text teacher. For classification, supervised contrastive learning (SupCon)~\cite{supcon} groups intra-class batch examples as positives and label-anchored contrastive learning~\cite{labelanchored} aligns instances with class-name text embeddings.

%=====================================================================
\section{Method}
\label{sec:training}
%=====================================================================

We extend \texttt{jina-embeddings-v5-omni}~\cite{jinav5omni} through staged continued training per task adapter, combining frozen shared base weights with output- and weight-space regularisation and proxy acceptance gating to mitigate forgetting across text and multimodal representations. Below we summarise the inherited model architecture (Section~\ref{sec:arch}), followed by our three training phases consisting of 20 stages (Section~\ref{sec:stages}), the research harness and training setup (Section~\ref{sec:proxy}), and the training data and objectives (Sections~\ref{sec:data}--\ref{sec:techniques}).

\subsection{Model architecture}
\label{sec:arch}

\modelnano{} and \modelsmall{} retain the exact inference architecture of \prednano{} and \predsmall{}~\cite{jinav5omni}. In \texttt{nano}, a 12-layer bidirectional EuroBERT text tower~\cite{jinav5text,eurobert} (768 width, 212M parameters) processes token sequences from a pretrained vision encoder (88M parameters, two-layer 11.8M MLP projector, of which \texttt{v5-omni} trained only the 2.4M second layer) and the Qwen2.5-Omni audio encoder~\cite{qwen25omni,whisper} (635M parameters, 1.0M linear projector), enclosed by learned modality-delimiter tokens. In \texttt{small}, the same audio encoder pairs with a 28-layer text tower (1024 width, 596M parameters), a 306M vision encoder, and 21.0M vision and 1.3M audio projectors. The L2-normalised final-token hidden state forms a 768- or 1024-dimensional embedding supporting Matryoshka truncation down to 32 dimensions~\cite{matryoshka}. Both scales expose dedicated adapter parameters across four tasks: retrieval (asymmetric query and document prefixes) and text matching, clustering and classification (one symmetric prefix each). Merging the active task's LoRAs~\cite{lora} into the base towers at inference keeps active parameters unchanged at 948M (\texttt{nano}, 986M unmerged across all four adapters) and 1,559M (\texttt{small}).

\subsection{Training phases and stages}
\label{sec:stages}

Initialising from the released Hugging Face checkpoints \href{https://huggingface.co/jinaai/jina-embeddings-v5-omni-nano}{\prednano{}} and \href{https://huggingface.co/jinaai/jina-embeddings-v5-omni-small}{\predsmall{}}~\cite{jinav5omni}, continued training proceeds independently for each of the four tasks across three progressive training phases consisting of 20 training stages in total (Figure~\ref{fig:graph}, preceded by Phase~0 training-speed optimisation in Section~\ref{sec:proxy}):

\begin{enumerate}[leftmargin=*]
\item \textbf{Projector (Phase~1).} Only the modality projector (vision or audio) and the modality-delimiter token embeddings of that branch are trained. Both modality encoders and the text tower (configured with the task-specific LoRA inherited from \texttt{v5-omni}) remain frozen.
\item \textbf{Projector and encoder (Phase~2).} A LoRA adapter is introduced into the modality encoder (vision or audio) and trained jointly with that modality's projector and delimiter token embeddings, while the encoder base weights and text tower remain frozen.
\item \textbf{Full model (Phase~3).} The adapted vision and audio branches of the task are combined, and the task's text-tower LoRA is jointly trained alongside both modality projectors, both encoder LoRAs and the delimiter token embeddings on multimodal and text corpora, with self-distillation on text inputs towards the frozen \texttt{v5-omni} reference checkpoint (configured with that task's adapter) to preserve text embeddings.
\end{enumerate}

Phases~1 and~2 execute in separate stages for the vision branch and the audio branch. Because the shared text backbone and encoder base weights remain frozen throughout both phases, the vision branch modifies only the vision projector, vision-encoder LoRA and vision delimiter embeddings, while the audio branch modifies only the audio projector, audio-encoder LoRA and audio delimiter embeddings. Since these two parameter subsets are strictly disjoint, the two branches require no intermediate joint alignment prior to Phase~3 and merge directly via parameter union ($\cup$ in Figure~\ref{fig:graph}) to initialise each task's Phase~3 stage. Within each branch, a stage checkpoint initialises subsequent stages only if it improves on its proxy benchmark (Section~\ref{sec:proxy}). Otherwise, subsequent stages start from the preceding accepted checkpoint. Across Phases~1--3, the base weights of the text tower, vision encoder and audio encoder remain frozen. The task and phase determine which projectors, delimiter token embeddings and LoRA adapters we train (Table~\ref{tab:trainable}). Because the four tasks share only these frozen base weights and no trainable parameters, the trained adapters of all four tasks combine directly into a single checkpoint.

To address weak visual clustering after the 20 stages, we trained only the final weight matrix of the clustering vision projector. We separately refined the corresponding classification matrix on fine-grained images. Both updates used anchors to limit embedding drift and left retrieval unchanged. We chose the settings manually outside the harness (Appendix~\ref{app:hparams}).

For \modelnano{}, we count trainable parameters per run across all 20 stages of the final training pass, including discarded updates. Phase~1 has 1.0M trainable parameters for audio and 11.8M for vision. In Phase~2, the counts are 23.6M--70.8M for audio and 16.5M for vision. The upper bound for audio comes from fine-tuning the stacked encoder LoRAs from three classification runs. In Phase~3, the count ranges from 1.7M in a retrieval run that trained only the text LoRA in the last three layers to 47.9M in clustering and classification runs.

\begin{table}[t]
\caption{Trained components per task. Shared base weights are frozen across all tasks.}
\label{tab:trainable}
\small
\setlength{\tabcolsep}{4pt}
\begin{tabular}{@{}lcc@{}}
\toprule
Component & \texttt{v5-omni} & \texttt{v5.1-omni} \\
\midrule
Text-tower LoRA & frozen (\texttt{v5-text}) & further trained$^{*}$ \\
Vision projector (2-layer MLP) & 2nd layer trained & both layers trained \\
Audio projector & trained & further trained \\
Modality-delimiter tokens & trained & further trained \\
Vision-encoder LoRA & -- & trained \\
Audio-encoder LoRA & -- & trained$^{\dagger}$ \\
\bottomrule
\end{tabular}

\smallskip
\parbox{0.96\columnwidth}{\raggedright\footnotesize $^{*}$Text matching and classification in \texttt{nano}, and text matching, clustering and classification in \texttt{small}. $^{\dagger}$Text matching and classification in \texttt{nano}, and all four tasks in \texttt{small} (Table~\ref{tab:final}).}
\end{table}

\begin{figure*}[t]
\centering
\begin{tikzpicture}[
  st/.style={draw=black!60, rounded corners=1.5pt, minimum width=1.45cm, minimum height=0.42cm, font=\scriptsize, inner sep=1pt, fill=#1},
  st/.default=white,
  mg/.style={draw=black!60, circle, inner sep=0.8pt, font=\tiny, fill=gray!15},
  mc/.style={draw=black!60, circle, inner sep=1.1pt, font=\tiny, fill=violet!12},
  ar/.style={-{Stealth[length=3pt]}, black!60},
  hd/.style={font=\scriptsize\bfseries},
  lb/.style={font=\scriptsize},
]
\def\rowgap{0.56}
\def\pitch{1.78}
\def\ymid{-3.4}
% column x positions
\def\xmz{0.69} \def\xsp{3.28} \def\xms{5.32} \def\xbus{5.70} \def\xp{7.38} \def\xe{10.22} \def\xmm{12.02} \def\xf{13.88} \def\xr{15.72} \def\xrel{16.82}
% phase columns
\fill[violet!7, rounded corners=3pt] (\xsp-1.58,2.25) rectangle (\xsp+1.58,-6.8);
\foreach \x/\w in {\xp/2.60,\xe/2.60,\xf/2.72} \fill[teal!8, rounded corners=3pt] (\x-0.5*\w,2.25) rectangle (\x+0.5*\w,-6.8);
% headers
\node[hd] at (\xsp,2.02) {Phase 0};
\node[lb, text=black!75, align=center, anchor=north] at (\xsp,1.84) {\icS\enspace training speed\\optimisation};
\node[hd] at (\xp,2.02) {Phase 1};
\node[lb, anchor=north] at (\xp,1.84) {\begin{tabular}{@{}c@{\,}l@{}}\icT & projector\\[1pt]\icT & delimiter tokens\\[1pt]\icF & encoder LoRA\\[1pt]\icF & text LoRA\end{tabular}};
\node[hd] at (\xe,2.02) {Phase 2};
\node[lb, anchor=north] at (\xe,1.84) {\begin{tabular}{@{}c@{\,}l@{}}\icT & projector\\[1pt]\icT & delimiter tokens\\[1pt]\icT & encoder LoRA\\[1pt]\icF & text LoRA\end{tabular}};
\node[hd] at (\xf,2.02) {Phase 3};
\node[lb, anchor=north] at (\xf,1.84) {\begin{tabular}{@{}c@{\,}l@{}}\icT & projectors\\[1pt]\icT & delimiter tokens\\[1pt]\icT & encoder LoRAs\\[1pt]\icT & text LoRA\end{tabular}};
\node[hd] at (\xrel,2.02) {Release};
\node[lb,text=black!70, align=center, anchor=north] at (\xrel,1.84) {assemble\\four adapters};
% start checkpoint
\node[st, minimum width=1.38cm] (m0) at (\xmz,\ymid) {\texttt{v5-omni}};
% Phase 0 5 stages
\node[st=violet!14, minimum width=2.80cm] (sp0) at (\xsp,-0.80) {\icV\enspace projector};
\node[st=violet!14, minimum width=2.80cm] (sp1) at (\xsp,-2.10) {\icA\enspace projector};
\node[st=violet!14, minimum width=2.80cm] (sp2) at (\xsp,-3.40) {\icV\enspace projector + encoder};
\node[st=violet!14, minimum width=2.80cm] (sp3) at (\xsp,-4.70) {\icA\enspace projector + encoder};
\node[st=violet!14, minimum width=2.80cm] (sp4) at (\xsp,-6.00) {\icV\,+\,\icA\enspace full};
\node[mc] (ms) at (\xms,\ymid) {\faCodeBranch};
\foreach \s in {0,...,4} {
  \draw[ar] (m0.east) -- (sp\s.west);
  \draw[ar] (sp\s.east) -- (ms);
}
\draw[black!60] (ms.east) -- (\xbus,\ymid);
% task rows
\foreach \t/\name/\ic in {0/retrieval/\faSearch,1/text-matching/\faEquals,2/clustering/\faProjectDiagram,3/classification/\faTags} {
  \pgfmathsetmacro{\yv}{-0.45-\t*\pitch}
  \pgfmathsetmacro{\ya}{-0.45-\t*\pitch-\rowgap}
  \pgfmathsetmacro{\yc}{-0.45-\t*\pitch-0.5*\rowgap}
  \draw[black!25, rounded corners=3pt, fill=black!4, fill opacity=0.6] (6.00,\yv+0.68) rectangle (15.30,\ya-0.3);
  \node[lb, anchor=west] at (6.12,\yv+0.44) {\textcolor{black!70}{\ic}\enspace\textbf{\name{} adapter}};
  \node[st=teal!18, minimum width=1.25cm] (pv\t) at (\xp,\yv) {\icV};
  \node[st=teal!18, minimum width=1.25cm] (pa\t) at (\xp,\ya) {\icA};
  \node[st=teal!18, minimum width=1.25cm] (ev\t) at (\xe,\yv) {\icV};
  \node[st=teal!18, minimum width=1.25cm] (ea\t) at (\xe,\ya) {\icA};
  \node[mg] (mm\t) at (\xmm,\yc) {$\cup$};
  \ifnum\t=0 \node[st=gray!12, minimum width=1.55cm] (f\t) at (\xf,\yc) {\icV\,+\,\icA};\else \node[st=teal!18, minimum width=1.55cm] (f\t) at (\xf,\yc) {\icV\,+\,\icA};\fi
  \draw[ar, rounded corners=2pt] (\xbus,\ymid) |- (pv\t.west);
  \draw[ar, rounded corners=2pt] (\xbus,\ymid) |- (pa\t.west);
  \draw[ar] (pv\t) -- (ev\t);
  \draw[ar] (pa\t) -- (ea\t);
  \draw[ar] (ev\t.east) -- (mm\t);
  \draw[ar] (ea\t.east) -- (mm\t);
  \draw[ar] (mm\t) -- (f\t);
}
\node[mg] (mr) at (\xr,\ymid) {$\cup$};
\foreach \t in {0,...,3} \draw[ar] (f\t.east) -- (mr);
\node[st, minimum width=1.38cm] (rel) at (\xrel,\ymid) {\texttt{v5.1-omni}};
\draw[ar] (mr) -- (rel);
% legend
\node[lb] (leg) at (8.75,-7.28) {%
  \icS\ training speed\hspace{0.6em}%
  \icT\ trained\hspace{0.6em}%
  \icF\ frozen\hspace{0.6em}%
  \icV\ vision\hspace{0.6em}%
  \icA\ audio\hspace{0.8em}%
  \tikz[baseline=-0.55ex]\node[st=violet!14, minimum width=0.42cm, minimum height=0.28cm]{};\ training-speed stage\hspace{0.6em}%
  \tikz[baseline=-0.55ex]\node[st=teal!18, minimum width=0.42cm, minimum height=0.28cm]{};\ training stage\hspace{0.6em}%
  \tikz[baseline=-0.55ex]\node[st=gray!12, minimum width=0.42cm, minimum height=0.28cm]{};\ discarded in both models\hspace{0.6em}%
  \tikz[baseline=-0.55ex]\node[mc, inner sep=0.7pt]{\faCodeBranch};\ code merge\hspace{0.6em}%
  \tikz[baseline=-0.55ex]\node[mg, inner sep=0.5pt]{$\cup$};\ parameter union%
};
\end{tikzpicture}
\caption{Continued-training stage graph. Preceding weight training, Phase~0 optimises training speed across five parallel stages and merges the resulting code changes (Section~\ref{sec:proxy}). Across the 20 training stages of Phases~1--3, each task adapter trains its vision and audio branches separately before combining them via disjoint parameter union ($\cup$) for joint training with the text LoRA.}
\label{fig:graph}
\end{figure*}
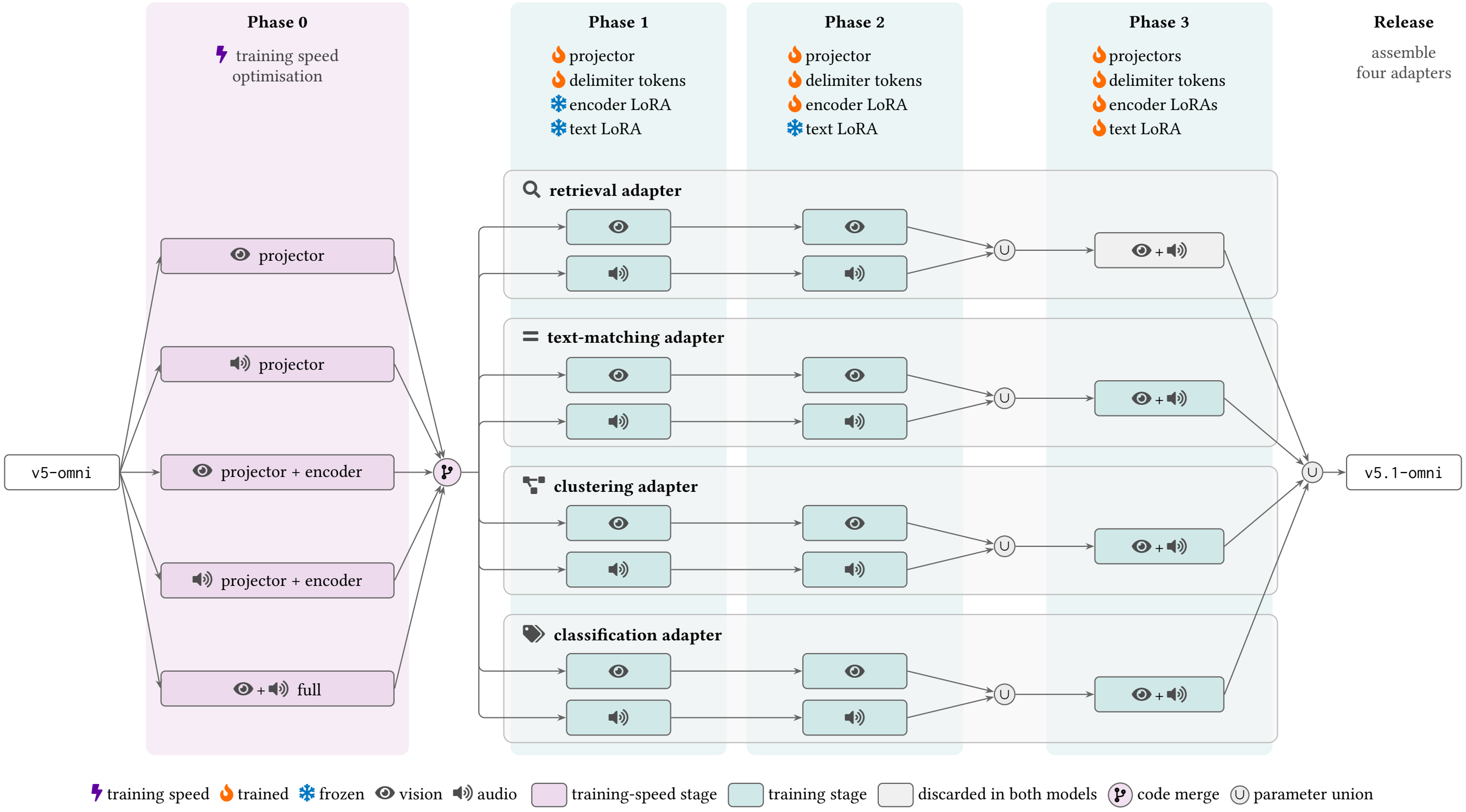

\subsection{Research harness}
\label{sec:proxy}

Within our predefined stage graph (Section~\ref{sec:stages}), an automated research harness ran 1,920 experiments on \prednano{} on one 4-GPU NVIDIA A100-40GB node. Before recipe search, Phase~0 (Figure~\ref{fig:graph}) executed 300 experiments across five parallel stages to optimise training speed on A100-40GB GPUs without affecting loss or saving model weights. We folded frozen LoRA updates into the base weights, cached and prefetched frozen encoder outputs, applied FlashAttention~\cite{flashattention} to packed variable-length audio sequences and preprocessed media in batches on the GPU. We merged the accepted changes into a single codebase and achieved $2.6\times$ and $3.9\times$ speedups on the vision and audio projectors, $1.7\times$ and $6.1\times$ on the vision and audio projector-and-encoder stages, and $2.0\times$ on the full model. Across the 20 training stages of Phases~1--3, the remaining 1,620 experiments tuned per-stage dataset mixtures, objectives and hyperparameters (Sections~\ref{sec:data}--\ref{sec:techniques}), training for 2,000 steps per stage (4,000 for the classification vision projector and Phase~2 text-matching audio stage) at batch size 256 (64 for video).

Because evaluating thousands of checkpoints across all five complete benchmarks is computationally prohibitive, candidate checkpoints are scored on fast proxy benchmarks (Section~\ref{sec:eval} uses the complete benchmarks). Each stage's proxy benchmark retains all relevant tasks from MTEB, MIEB, MAEB, MVEB and MMEB-V3 while keeping only high-variance examples solved by $>0\%$ and $<95\%$ of a checkpoint panel~\cite{kipnis2025metabench} and pooling retrieval positives with top panel negatives~\cite{mmteb}, embedding under 1\% of all benchmark items overall (0.3\%--11\% per benchmark). In both development and the final release pass, a stage is retained only if it improves on its initialisation checkpoint by at least 0.5 proxy points without visual document retrieval regression relative to \texttt{v5-omni} (not a held-out validation, Section~\ref{sec:limits}).

In Phases~1--3, we use rank-32 LoRAs ($\alpha = 32$) across adapted transformer layers, AdamW by default, gradient clipping at 1.0, gradient caching~\cite{gradcache}, and bf16 mixed precision with fp32 projector and delimiter weights (Appendix~\ref{app:hparams}). To produce \modelnano{} and \modelsmall{}, we ran one pass through Phases~1--3 from \texttt{v5-omni} using the merged Phase~0 codebase at twice the batch size (512, or 128 for video), warm-up and step budget (4,000 or 8,000 steps) on two 4-GPU A100-40GB nodes (8 GPUs, 497 A100-40GB-equivalent GPU-hours) for \texttt{nano} and one to eight nodes (4--32 GPUs via a $3\times$ transformer compute scaling factor, 1,721 GPU-hours) for \texttt{small}. Across these 20 stages, learning rates, loss weights, batch sizes and step budgets transferred unchanged to \texttt{small}, adjusting only the Matryoshka ceiling (768 to 1024), GPU counts and gradient-cache chunk sizes.

\subsection{Training data}
\label{sec:data}

\begin{figure}[t]
\centering
\includegraphics[width=\columnwidth]{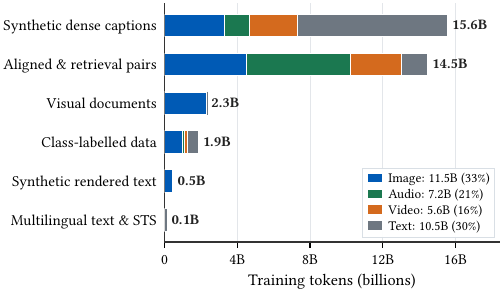}
\caption{Training tokens (34.8B total) across data categories and modalities in the retained stages of \modelnano{} (\modelsmall{} follows a similar distribution at 29.6B tokens). Text-only batches are used only in Phase~3 (0.6B tokens).}
\label{fig:data}
\end{figure}

Because the \texttt{v5-text} backbones and initial task LoRAs were already trained on over 300 multilingual text datasets ($\sim$455M text pairs and tuples on \texttt{nano} and $\sim$231M on \texttt{small})~\cite{jinav5text}, continued training for \texttt{v5.1-omni} concentrates on multimodal data: across the retained stages, \modelnano{} processes 34.8B tokens (11.5B image, 7.2B audio, 5.6B video and 10.5B text, vs.\ 29.6B total on \modelsmall{}), with 98\% of tokens coming from multimodal batches (Figure~\ref{fig:data}). Relative to \texttt{v5-omni}~\cite{jinav5omni}, our mixture substantially increases both the amount and diversity of multimodal training data across images, documents, video and audio. Following vision--language alignment practice~\cite{llava,sharegpt4v,docci,molmo}, Phases~1 and~2 centre on synthetic dense captions (15.6B tokens, 44.7\% on \modelnano{}), comprising paragraph-level descriptions synthetically generated across images, video clips, speech, environmental sound and music, supplemented by public caption, retrieval and visual question-answering pairs (14.5B tokens, 41.5\%).

Task-specific branches incorporate targeted data alongside Phase~3's shift to task-targeted supervision. Retrieval Phases~1--2 add visual documents, charts, tables and slides (2.3B tokens, 6.7\%). Classification adds class-labelled visual, audio, video and text corpora (1.9B tokens, 5.3\%). Text-matching Phases~2--3 add synthetically rendered caption and sentence images across Latin and non-Latin scripts~\cite{pixel,sbertdistill} (0.5B tokens, 1.4\%), and Phase~3 includes text-only batches (35\% of Phase~3 steps, 0.6B tokens across text classification and 0.1B multilingual text pairs and STS). We screened the training corpora against the evaluation splits of all five benchmarks. For the two additional vision updates, we also excluded the training rows we could identify as examples used to fit the benchmark classifiers (Appendix~\ref{app:hparams}).

\subsection{Task-specific training objectives}
\label{sec:techniques}

Let $u^{(k)} = u_{1:k} / \|u_{1:k}\|_2$ denote the L2-normalised $k$-dimensional prefix of an embedding $u \in \mathbb{R}^{d}$ for $k \in \mathcal{M} = \{32, 64, 128, 256, 512, d\}$ ($d = 768$ for \texttt{nano}, $1024$ for \texttt{small}), and let $s_k(u,v) = \langle u^{(k)}, v^{(k)} \rangle$ denote prefix cosine similarity. Every contrastive, ranking and media-distillation term $\ell(k)$ is summed over all Matryoshka prefixes~\cite{matryoshka}, $\tilde{\ell} = \sum_{k \in \mathcal{M}} \ell(k)$, and paired at full dimensionality $d$ with the Global Orthogonal Regulariser (GOR)~\cite{gor,embeddinggemma,jinav5text} over each encoded side $Z = \{z_i\}_{i=1}^{|B|}$ of a batch $B$ to spread vectors uniformly on the unit sphere and preserve ranking under low-bit quantization:
\begin{equation}
\mathcal{L}_{\mathrm{GOR}}(Z) = \frac{1}{|B|(|B|-1)} \sum_{i \neq j} \langle z_i, z_j \rangle^2.
\end{equation}
On paired batches $B = \{(q_i, d_i)\}_{i=1}^{|B|}$ with candidate pool $\mathcal{D}_i$ (in-batch positives $\{d_j\}_{j=1}^{|B|}$ plus up to four mined hard negatives per anchor), Phases~1--2 and Phase~3 retrieval and text matching optimise symmetric InfoNCE~\cite{infonce} ($\tau = 0.02$, or $\tau = 0.04$ in Phase~3 text matching), whereas Phase~3 clustering optimises the CoSENT pairwise ranking loss~\cite{cosent} ($\tau = 0.05$) over intra-cluster ($\mathcal{P}^+$) and inter-cluster ($\mathcal{P}^-$) pairs:
\begin{align}
\ell_{\mathrm{NCE}}(k) &= -\frac{1}{2|B|}\sum_{i=1}^{|B|}\!\left(\log\frac{e^{s_k(q_i, d_i)/\tau}}{\sum_{c \in \mathcal{D}_i} e^{s_k(q_i, c)/\tau}} \right.\nonumber\\[-2pt]
&\qquad\qquad\qquad\left.{} + \log\frac{e^{s_k(d_i, q_i)/\tau}}{\sum_{j=1}^{|B|} e^{s_k(d_i, q_j)/\tau}}\right), \\
\ell_{\mathrm{CoSENT}}(k) &= \log\!\Biggl(1 + \sum_{\substack{(i,j)\in\mathcal{P}^+\\(u,v)\in\mathcal{P}^-}} e^{(s_k(z_u, z_v) - s_k(z_i, z_j))/\tau}\Biggr).
\end{align}

To prevent representation drift relative to a frozen reference encoder $f_{\theta_0}$ (initialised from \texttt{v5-omni}), we apply a batch-level cosine distillation loss~\cite{lwf,sbertdistill}:
\begin{equation}
\mathcal{L}_{\mathrm{anchor}}(B) = \frac{1}{|B|}\sum_{x \in B}\sum_{k \in \mathcal{M}} \bigl(1 - s_k(f_{\theta}(x), f_{\theta_0}(x))\bigr).
\end{equation}
In Phase~2 retrieval vision adaptation, training on photographs and video degrades visual document retrieval if unregularised, yet applying $\mathcal{L}_{\mathrm{anchor}}$ to every visual batch suppresses general visual gains. We therefore apply $\mathcal{L}_{\mathrm{anchor}}$ selectively ($\lambda_{\mathrm{doc}} = 128$) only to visual-document batches $B \subset \mathcal{D}_{\mathrm{doc}}$, which constitute 20\% of image steps and are sampled across seven visual-document corpora in proportion to $N^{0.5}$ (where $N$ is corpus size), while setting its weight to zero on natural-image and video batches (Phase~1 retrieval vision uses $\lambda = 64$ across image batches). The same cosine loss distils frozen text embeddings into rendered sentence images in Phase~3 text matching ($\lambda = 6$)~\cite{sbertdistill} and, evaluated at full width $d$ on text batches, anchors Phase~3 text representations to \texttt{v5-omni} ($\lambda \in \{1, 10, 100\}$, Table~\ref{tab:hparams}).

Because instance-level caption contrast does not explicitly group distinct examples of the same category~\cite{supcon,labelanchored}, classification stages combine $\tilde{\ell}_{\mathrm{NCE}}$ on caption batches with Supervised Contrastive ($\tau_{\mathrm{SC}} = 0.1$)~\cite{supcon} and Label-Anchored Contrastive ($\tau_{\mathrm{LA}} = 0.01$)~\cite{labelanchored} losses on class-labelled batches $B = \{(x_i, y_i)\}_{i=1}^{|B|}$ with distinct batch classes $\mathcal{C}(B)$ and class-name text embeddings $\{t_c\}_{c \in \mathcal{C}(B)}$:
\begin{align}
\ell_{\mathrm{SupCon}}(k) &= -\frac{1}{|B^*|}\sum_{i \in B^*}\frac{1}{|P(i)|}\sum_{p \in P(i)} \log\frac{e^{s_k(z_i, z_p)/\tau_{\mathrm{SC}}}}{\sum_{a \neq i} e^{s_k(z_i, z_a)/\tau_{\mathrm{SC}}}}, \\
\ell_{\mathrm{LA}}(k) &= -\frac{1}{|B|}\sum_{i=1}^{|B|} \log\frac{e^{s_k(z_i, t_{y_i})/\tau_{\mathrm{LA}}}}{\sum_{c \in \mathcal{C}(B)} e^{s_k(z_i, t_c)/\tau_{\mathrm{LA}}}},
\end{align}
where $P(i) = \{p \neq i : y_p = y_i\}$ and $B^* = \{i : |P(i)| > 0\}$. Combining these components by stage (exact weights in Table~\ref{tab:hparams}), Phases~1--2 minimise $\tilde{\ell}_{\mathrm{NCE}} + \mathcal{L}_{\mathrm{GOR}}$ on paired batches, adding $\lambda_{\mathrm{doc}}\mathcal{L}_{\mathrm{anchor}}$ on $B \subset \mathcal{D}_{\mathrm{doc}}$ in retrieval vision and $\tilde{\ell}_{\mathrm{SupCon}} + \tilde{\ell}_{\mathrm{LA}}$ on class-labelled batches in classification. Phase~3 minimises the task objective ($\tilde{\ell}_{\mathrm{NCE}}$, $\tilde{\ell}_{\mathrm{CoSENT}}$, or $\tilde{\ell}_{\mathrm{SupCon}} + \tilde{\ell}_{\mathrm{LA}}$) plus $\mathcal{L}_{\mathrm{GOR}}$ and full-width text self-distillation, with rendered-text distillation in text matching. Finally, three regularisers stabilise updates (Appendix~\ref{app:further}): SpecAugment~\cite{specaugment} masks contiguous mel-spectrogram time and frequency bands during Phase~2 audio projector-and-encoder training (strong masking for retrieval, light masking for text matching, Tables~\ref{tab:hparams} and~\ref{tab:specaug}), Phase~3 classification averages weights uniformly across three random seeds~\cite{modelsoups}, and Phase~3 clustering retains 25\% of the text-LoRA update via linear weight interpolation~\cite{wiseft}.

%=====================================================================
\section{Results}
\label{sec:eval}
%=====================================================================

\subsection{Benchmarks and evaluation protocol}
\label{sec:protocol}

We evaluate across five complete public benchmarks: MTEB(\allowbreak Multilingual, v2)~\cite{mteb,mmteb} for text (131 tasks), MIEB~\cite{mieb} for images (130 tasks), MAEB~\cite{maeb} for audio (30 tasks), MVEB~\cite{mveb} for video and audio-visual inputs (23 tasks), and MMEB-V3~\cite{mmebv3} for mixed-modality tasks (190 tasks, from which we also report the 24-task visual document retrieval subset, VisDoc). Each benchmark score is the unweighted arithmetic mean across its constituent tasks in points (0--100, matching \texttt{Mean (Task)} in MTEB and \texttt{Overall} in MMEB-V3, with task-type means in Appendix~\ref{app:types} and per-task scores in Appendix~\ref{app:pertask}). The five-benchmark mean weights each benchmark equally. A task shared by several benchmarks contributes to each of them. For MTEB, MIEB, MAEB and MVEB, we use scores from the \href{https://github.com/embeddings-benchmark/results/tree/e0babb17beef339503503eec298e838473eac3c6}{MTEB results repository} whenever they cover all tasks, splits and subsets of a benchmark as defined in MTEB~2.28.2. Otherwise, we evaluate the full benchmark ourselves. Dataset revisions can differ across submissions. Appendix~\ref{app:types} lists the sources and describes how we matched the AVE training pool and Clotho query set. Across these four benchmarks, \texttt{nano} and \texttt{small} share a fixed mapping from task type to LoRA adapter within each model version (Table~\ref{tab:types} in Appendix~\ref{app:types}). For \texttt{v5.1-omni}, we prefix audio and video inputs to the text matching adapter with \texttt{Document:} followed by a space. All four models use the retrieval adapter on MMEB-V3. For our own evaluations of external models, we use model-specific configurations, such as native-resolution images for LCO-\allowbreak Embedding-\allowbreak Omni. Models lacking modalities required by a benchmark (such as audio in MAEB, 18 of 23 MVEB tasks, and 11 of 190 MMEB-V3 tasks) are omitted (``--'') on that benchmark in Table~\ref{tab:main}.

\subsection{Benchmark results}
\label{sec:rivals}

\begin{table*}[t]
\centering
\small
\setlength{\tabcolsep}{4.8pt}
\caption{Full-benchmark task means (points) ordered by active parameters across text (T), image (I), audio (A) and video (V). We compute means and differences before rounding. ``--'' indicates an unsupported modality. Bold marks column maxima (breakdown in Appendix~\ref{app:types}).}
\label{tab:main}
\begin{tabular}{@{}llccccccc@{}}
\toprule
Model & Params & Modalities & MTEB (131) & MIEB (130) & MAEB (30) & MVEB (23) & MMEB-V3 (190) & Mean \\
\midrule
Qwen3-Embedding-0.6B~\cite{qwen3embedding} & 0.60B & T & 64.3 & -- & -- & -- & -- & -- \\
EmbeddingGemma~2~\cite{embeddinggemma2} & 0.74B & T, I, A, V & 60.5 & 60.0 & 49.3 & 54.6 & 42.3 & 53.4 \\
\prednano{}~\cite{jinav5omni} & 0.95B & T, I, A, V & 65.5 & 47.9 & 50.1 & 37.5 & 39.0 & 48.0 \\
\textbf{\modelnano{} (ours)} & 0.95B & T, I, A, V & 65.5 & 55.4 & 53.9 & 49.5 & 42.2 & 53.3 \\
Nemotron-3.5-Embed-1B~\cite{nemotron35} & 1.14B & T, I & 56.7 & 37.7 & -- & -- & -- & -- \\
\predsmall{}~\cite{jinav5omni} & 1.56B & T, I, A, V & 67.0 & 58.2 & 50.4 & 46.8 & 42.3 & 52.9 \\
\textbf{\modelsmall{} (ours)} & 1.56B & T, I, A, V & \textbf{67.1} & 60.2 & 55.1 & 55.2 & 43.5 & 56.2 \\
Qwen3-VL-Embedding-2B~\cite{qwen3vlembedding} & 2.13B & T, I, V & 61.8 & 60.1 & -- & -- & -- & -- \\
BidirLM-Omni-2.5B-Embedding & 2.45B & T, I, A, V & 63.5 & 54.4 & 52.4 & 52.5 & 40.8 & 52.7 \\
LCO-Embedding-Omni-3B~\cite{lcoembedding} & 4.70B & T, I, A, V & 57.4 & 61.7 & 52.3 & 55.6 & 45.2 & 54.4 \\
Ovis-Omni-Embedding-3B~\cite{ovisembedding} & 4.70B & T, I, A, V & 60.2 & 60.9 & \textbf{61.1} & \textbf{66.3} & \textbf{57.4} & \textbf{61.2} \\
Nemotron-3.5-Embed-8B~\cite{nemotron35} & 7.95B & T, I & 63.0 & 54.5 & -- & -- & -- & -- \\
LCO-Embedding-Omni-7B~\cite{lcoembedding} & 8.93B & T, I, A, V & 59.5 & \textbf{63.7} & 53.5 & 58.4 & 46.7 & 56.4 \\
e5-omni-7B & 8.93B & T, I, A, V & 58.1 & 61.6 & 52.5 & 55.5 & 48.0 & 55.1 \\
\bottomrule
\end{tabular}
\end{table*}

Relative to \texttt{v5-omni} (Table~\ref{tab:main}), both \texttt{v5.1-omni} models preserve multilingual text on MTEB (65.5 for both \texttt{nano} models, 67.1 vs.\ 67.0 on \texttt{small}) and visual document retrieval on VisDoc (72.5 vs.\ 72.4 and 73.1 vs.\ 71.9, Table~\ref{tab:types}), while improving substantially on every multimodal benchmark, led by video on MVEB (+12.0 and +8.4), images on MIEB (+7.5 and +2.0), audio on MAEB (+3.8 and +4.7) and mixed-modality tasks on MMEB-V3 (+3.2 and +1.2). Overall, the five-benchmark mean rises by 5.3 points on \modelnano{} (53.3) and by 3.3 points on \modelsmall{} (56.2).

In Figure~\ref{fig:headline}, \texttt{nano} scores higher than EmbeddingGemma~2 on MTEB and MAEB and lower on MIEB and MVEB. \texttt{small} scores higher than EmbeddingGemma~2 on all four, with margins of 0.2 points on MIEB and 0.6 on MVEB. Both models score higher on multilingual MTEB than all evaluated external baselines. Relative to \texttt{v5-omni}, the MTEB mean changes by less than 0.2 points at either size, although multilabel classification drops by 3.4 points on \texttt{nano} and 2.9 on \texttt{small} (Appendix~\ref{app:types}).

At fixed adapter assignments, the manual updates raised the five-benchmark mean by 0.32 points on \texttt{nano} and 0.15 on \texttt{small}. Image clustering gained 16.1 points on \texttt{nano}, driven by ImageNet-Dog15 (14.8 to 82.8), but lost 0.5 on \texttt{small}. Video clustering gained 9.4 and 6.4 points, respectively, as gains on Music-AVQA outweighed slight declines on MELD.

\subsection{Stage-wise contribution analysis}
\label{sec:stages-add}

Table~\ref{tab:final} covers the 20 stages before the two manual updates. It reports each stage's score change over its initialisation checkpoint on both its proxy benchmark (Section~\ref{sec:proxy}) and the corresponding full-benchmark tasks under that task's adapter (\texttt{MIEB-lite} in place of full \texttt{MIEB}). Vision stages average matched tasks across MIEB-lite, MVEB and visual MMEB-V3, audio stages average matched tasks across MAEB and audio MMEB-V3, and full-model stages average matched tasks across all five benchmarks. With the same stage configurations and +0.5-point proxy threshold, \texttt{nano} and \texttt{small} each retained 14 of the 20 stages, but their acceptance decisions differed for six stages. Phase~1 projector stages account for the largest gains, especially in classification (+20.2 vision and +14.9 audio proxy gain on \texttt{nano}), while Phase~2 vision projector-and-encoder stages add large gains in retrieval (+7.3) and text matching (+10.3). By contrast, Phase~2 audio projector-and-encoder stages fail the acceptance check across all four tasks on \texttt{nano} ($-$0.8 to $-$5.3, though retained for retrieval and clustering on \texttt{small}), while Phase~3 joint stages still introduce audio-encoder LoRAs for text matching and classification on \texttt{nano}. Phase~3 fails the acceptance check for retrieval in both sizes and for clustering on \texttt{nano} (+0.1), leaving the retrieval text LoRA in both models and the clustering text LoRA in \modelnano{} identical to \texttt{v5-omni}. Proxy and full deltas mostly agree in sign, with occasional mismatches in both directions (such as +1.0 full on the discarded \texttt{nano} Phase~2 text-matching audio stage and $-$7.8 full across the four clustering tasks on the retained \texttt{nano} clustering vision projector, Section~\ref{sec:limits}).

\begin{table}[t]
\caption{Per-stage gain ($\Delta$, points) on matched proxy and full benchmarks (\texttt{MIEB-lite} for images). Parenthesised stages ($< +0.50$ unrounded proxy $\Delta$) were discarded.}
\label{tab:final}
\small
\setlength{\tabcolsep}{2.8pt}
\begin{tabular}{@{}llrrrr@{}}
\toprule
 & & \multicolumn{2}{c}{Proxy $\Delta$} & \multicolumn{2}{c}{Full $\Delta$} \\
\cmidrule(lr){3-4}\cmidrule(l){5-6}
Task & Stage & nano & small & nano & small \\
\midrule
Retrieval & Proj.\ vision & +2.1 & +0.9 & +2.2 & +1.2 \\
 & Proj.\ audio & +3.2 & +5.4 & +3.5 & +3.4 \\
 & Proj.\ + enc.\ vision & +7.3 & +3.3 & +4.0 & +1.6 \\
 & Proj.\ + enc.\ audio & \textcolor{black!45}{($-$0.8)} & +1.8 & +0.2 & +1.4 \\
 & Full model & \textcolor{black!45}{($-$0.0)} & \textcolor{black!45}{(+0.0)} & +0.0 & +0.0 \\
\midrule
Text matching & Proj.\ vision & +2.5 & \textcolor{black!45}{(+0.5)} & +8.7 & +5.1 \\
 & Proj.\ audio & +14.0 & +7.8 & +10.1 & +8.7 \\
 & Proj.\ + enc.\ vision & +10.3 & +7.8 & +1.9 & +9.6 \\
 & Proj.\ + enc.\ audio & \textcolor{black!45}{($-$1.3)} & \textcolor{black!45}{($-$1.6)} & +1.0 & $-$0.0 \\
 & Full model & +3.7 & +0.8 & +0.9 & +0.7 \\
\midrule
Clustering & Proj.\ vision & +1.8 & +1.0 & $-$7.8 & +0.5 \\
 & Proj.\ audio & +1.8 & \textcolor{black!45}{($-$0.0)} & +0.9 & $-$0.7 \\
 & Proj.\ + enc.\ vision & +1.1 & \textcolor{black!45}{($-$0.9)} & +0.3 & $-$8.7 \\
 & Proj.\ + enc.\ audio & \textcolor{black!45}{($-$5.3)} & +1.0 & $-$1.6 & +1.1 \\
 & Full model & \textcolor{black!45}{(+0.1)} & +0.6 & +0.7 & +0.8 \\
\midrule
Classification & Proj.\ vision & +20.2 & +8.0 & +13.3 & +8.5 \\
 & Proj.\ audio & +14.9 & +9.5 & +10.0 & +6.9 \\
 & Proj.\ + enc.\ vision & +1.1 & +2.0 & +0.7 & +0.7 \\
 & Proj.\ + enc.\ audio & \textcolor{black!45}{($-$2.3)} & \textcolor{black!45}{($-$1.0)} & $-$0.7 & $-$1.4 \\
 & Full model & +3.6 & +5.4 & +4.2 & +4.2 \\
\bottomrule
\end{tabular}
\end{table}

\subsection{Dimensionality truncation and quantization}
\label{sec:quant}

\begin{figure*}[t]
\centering
\includegraphics[width=\textwidth]{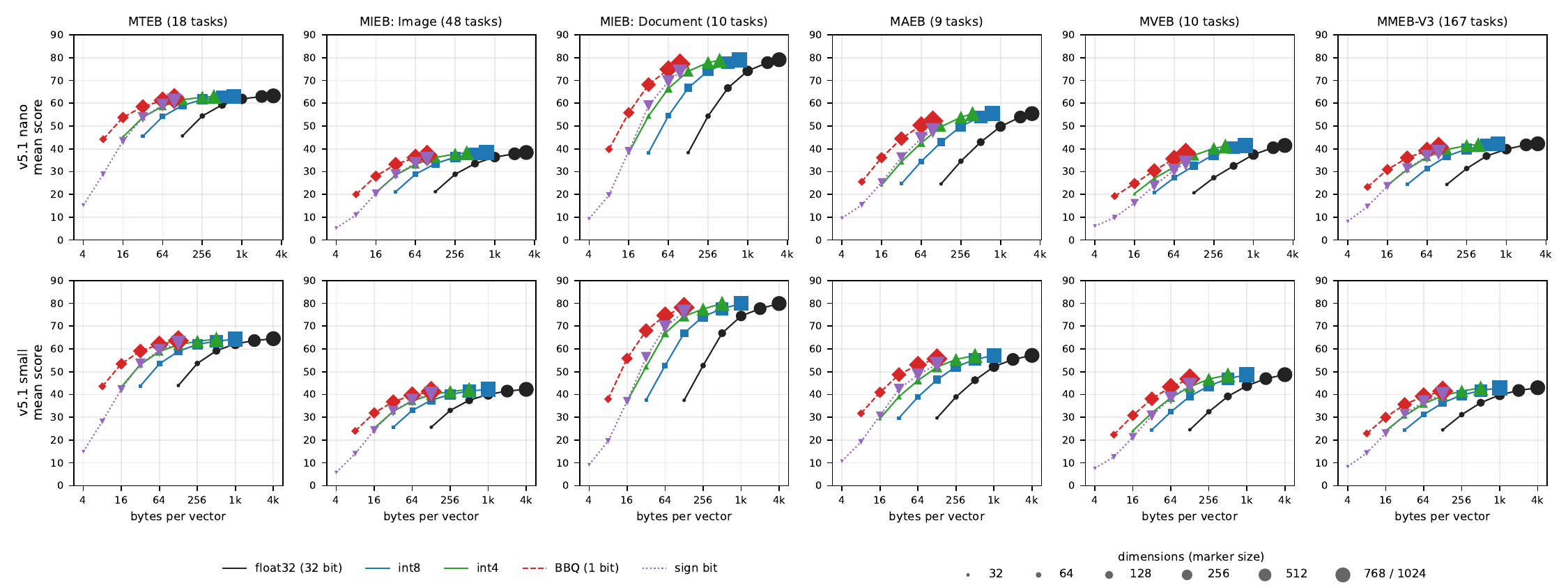}
\caption{Mean retrieval score vs.\ bytes per vector (log scale) for \modelnano{} (top) and \modelsmall{} (bottom) across the 262 retrieval tasks of the five benchmarks (full benchmarks, retrieval adapter). Marker size indicates Matryoshka dimension.}
\label{fig:quant}
\end{figure*}

Because every objective is summed over six Matryoshka prefix dimensions and paired with a global orthogonal spread-out regulariser (Section~\ref{sec:techniques}), the embeddings support post-hoc truncation and low-bit quantization. Figure~\ref{fig:quant} evaluates the retrieval adapters of both models across all 262 retrieval tasks of the five benchmarks, at each of the six prefix dimensions under 32-bit floating point, 8-bit or 4-bit scalar quantization, Elasticsearch Better Binary Quantization (BBQ) and one-bit sign quantization.

At full dimensionality, 8-bit and 4-bit quantization reduce retrieval scores by at most 0.2 and 0.4 points. One-bit BBQ reduces scores by 0.9 to 1.2 points on text and by 0.9 to 3.4 points on image, document, audio and video tasks. Rescoring the top candidates with full-precision vectors limits the reduction to at most 0.5 points. Truncation affects multimodal retrieval more than text retrieval: at 256 dimensions, scores decrease by 1.4 (nano) and 2.3 points (small) on text, by 2.0 to 5.7 points on image, audio and video, and by 4.9 and 5.5 points on visual documents. At 64 dimensions, visual documents lose the most (24.7 and 27.2 points). The \texttt{v5-omni} models lose more on the same visual document tasks: 7.0 (nano) and 9.9 points (small) at 256 dimensions, and 33.8 and 39.8 points at 64 dimensions. At a fixed storage budget, higher dimensionality at lower bit width is therefore preferable: 768-dimensional BBQ embeddings of \modelnano{} (96 bytes) reach 62.1 on text, compared with 61.9 for 256-dimensional floating-point embeddings (1,024 bytes).

%=====================================================================
\section{Ablation Analysis}
\label{sec:ablation}
%=====================================================================

We ablate document-selective self-distillation and the classification objectives on \modelnano{} under the development budget (Section~\ref{sec:proxy}: batch size 256, 2,000 steps, or 4,000 in Table~\ref{tab:cls}), reporting stage proxy scores alongside matched full-benchmark scores in points (one seed unless marked $^{\ast}$ for a three-seed mean, $\mathrm{SD}$ 0.6--1.0).

\subsection{Document-selective self-distillation}

\begin{table}[t]
\caption{Self-distillation anchor ($\mathcal{L}_{\mathrm{anchor}}$) in Phase~2 \texttt{nano} retrieval vision training (points, retrieval adapter, Proxy: 38 Docs / 111 Other, VisDoc: 24 tasks).}
\label{tab:anchor}
\footnotesize
\setlength{\tabcolsep}{1.8pt}
\begin{tabular}{@{}lccccccc@{}}
\toprule
 & \multicolumn{3}{c}{Proxy tasks} & \multicolumn{4}{c}{Full benchmarks} \\
\cmidrule(lr){2-4}\cmidrule(l){5-8}
Anchor & Stage & Docs & Other & VisDoc & MIEB-lite & MVEB & MMEB-V3 \\
\midrule
Initialisation & 54.3 & 78.9 & 45.8 & 71.4 & 44.1 & 32.9 & 35.9 \\
None & 59.1 & 73.9 & 54.0 & 69.2 & 47.4 & 33.2 & 37.4 \\
Uniform & 56.9 & \textbf{79.0} & 49.4 & \textbf{71.6} & 45.6 & \textbf{33.9} & 36.6 \\
Document-selective & \textbf{60.5} & 78.8 & \textbf{54.3} & 71.3 & \textbf{47.6} & 33.4 & \textbf{37.6} \\
\bottomrule
\end{tabular}
\end{table}

Table~\ref{tab:anchor} compares three regularisation configurations across the 149 proxy tasks (38 visual document tasks and 111 other tasks) and matched full benchmarks (24-task VisDoc, 51-task MIEB-lite, MVEB and MMEB-V3) of the Phase~2 retrieval vision stage (projector and vision-encoder LoRA). Without the anchor, the stage score increases from 54.3 to 59.1, whereas visual document retrieval decreases from 78.9 to 73.9. Applying the anchor uniformly to all image and video batches preserves document retrieval (79.0) but forfeits more than half of the improvement on the remaining 111 tasks (49.4 vs.\ 54.0). Restricting the anchor to document-page batches preserves document retrieval (78.8), attains the improvement of the unregularised configuration on the remaining tasks (54.3) and yields the highest stage score (60.5). The full benchmarks confirm this pattern: without the anchor, VisDoc drops by 2.2 points (71.4 to 69.2, and 74.4 to 71.3 on the six document tasks of MIEB-lite), whereas document-selective anchoring preserves VisDoc (71.3) and achieves the highest overall scores on MIEB-lite (47.6) and MMEB-V3 (37.6), while uniform anchoring forfeits about half of the overall gain (45.6 and 36.6) and MVEB stays within 1.0 point across rows. In development sweeps, increasing the weight of the uniform anchor traded stage score for document retrieval, whereas under document-selective anchoring document retrieval improved up to a weight of 128 and both scores remained stable up to 2048. When the text-tower LoRA is additionally adapted in Phase~3, no hyperparameter configuration improved aggregate retrieval without degrading visual document retrieval (Section~\ref{sec:stages-add}).

\subsection{Classification objectives}

\begin{table}[t]
\caption{Classification objectives in Phase~1 vision-projector training on \texttt{nano} (points, 4,000 steps, $^{\ast}$3-seed mean). Full MIEB-lite covers its 15 classification tasks.}
\label{tab:cls}
\footnotesize
\setlength{\tabcolsep}{1.5pt}
\begin{tabular}{@{}lccccccc@{}}
\toprule
 & \multicolumn{4}{c}{Proxy tasks} & \multicolumn{3}{c}{Full benchmarks} \\
\cmidrule(lr){2-5}\cmidrule(l){6-8}
Configuration & Stage & MIEB & MVEB & MMEB-V3 & MIEB-lite & MVEB & MMEB-V3 \\
\midrule
Initialisation & 30.0 & 38.1 & 20.4 & 10.9 & 35.5 & 28.8 & 35.5 \\
Captions only & 37.5 & 44.7 & 28.6 & 20.5 & 36.6 & 33.7 & 35.9 \\
SupCon only & 41.9 & 51.2 & 28.1 & 21.4 & \textbf{41.4} & 33.6 & 35.9 \\
Label-anchored only$^{\ast}$ & 44.5 & 51.6 & 28.9 & 31.4 & 39.6 & 33.8 & \textbf{36.6} \\
Both losses$^{\ast}$ & \textbf{45.2} & 52.8 & 29.0 & 31.2 & 40.9 & \textbf{33.9} & \textbf{36.6} \\
\bottomrule
\end{tabular}
\end{table}

Table~\ref{tab:cls} ablates the training objective in the vision-projector stage of the classification adapter under its development budget of 4,000 optimiser steps. Training on caption pairs alone increases the stage score from 30.0 to 37.5. Adding class-labelled datasets yields the largest improvement, reaching 45.2 with both losses. The label-anchored contrastive loss accounts for most of this improvement, predominantly on MMEB-V3, where the supervised contrastive loss alone attains 21.4. Combining both losses improves the stage score by a further 0.7 points over the label-anchored loss alone, within the inter-seed spread. This improvement originates from MIEB, where the combination scores higher for each of the three seeds. On the full benchmarks the differences are smaller, because only the classification tasks use this adapter: caption pairs alone account for the MVEB improvement (28.8 to 33.7), the label-anchored loss increases MMEB-V3 from 35.9 to 36.6, and the two label-anchored configurations differ by less than 0.1 points on both benchmarks. On the 15 classification tasks of MIEB-lite, class-labelled data increases the score from 36.6 to between 39.6 and 41.4: single-seed SupCon alone (41.4) and the three-seed combination of both losses (40.9, range 40.2--41.4) perform comparably within the inter-seed spread, ahead of the label-anchored loss alone (39.6, range 39.1--40.3). Across benchmarks, the two losses are complementary: the supervised contrastive loss mainly improves linear-probe classification (68.3 vs.\ 64.4 on MIEB-lite's eight linear-probe tasks), whereas the label-anchored loss mainly improves zero-shot and MMEB-V3 classification, which match images to class names (25.3 vs.\ 13.5 on MMEB-V3's ten image classification tasks, with both losses reaching 66.5 and 24.9).

%=====================================================================
\section{Limitations}
\label{sec:limits}
%=====================================================================

Three limitations apply. First, our ablations (Section~\ref{sec:ablation}) use \modelnano{} at the reduced development budget with mostly a single random seed, and the final release pass trains each stage once. Gains observed at the development budget do not always hold at the larger release budget: for example, Phase~2 audio projector-and-encoder training improved all four tasks during development on \texttt{nano} yet failed the +0.5-point acceptance check for all four tasks in the final \modelnano{} release run (Table~\ref{tab:final}). Second, gating stages on subsampled proxy benchmarks avoids costly full evaluations after every stage, yet proxy and full-benchmark deltas occasionally diverge in both directions (Table~\ref{tab:final}): discarded stages can still improve on the full benchmark (such as \texttt{nano} Phase~2 text-matching audio adaptation at $-$1.3 proxy vs.\ +1.0 full), and retained stages can regress on it (\texttt{nano} clustering vision-projector adaptation at +1.8 proxy vs.\ $-$7.8 full, driven by a drop on one of the four matched clustering tasks). Furthermore, proxy examples are drawn from the evaluation suites rather than disjoint held-out tasks, and we transferred the settings of the 20 stages from \texttt{nano} to \texttt{small} without dedicated search. Benchmark results informed the design and retention of the manual updates, limiting conclusions about transfer to unseen tasks. Third, we evaluated the training recipe at two model sizes within the \texttt{v5-omni} family. Its applicability to other architectures and its effectiveness relative to independently tuned single-stage joint training remain open questions. Given our compute budget, the research harness optimised each stage independently. We did not ablate cross-stage interactions or test every stage-specific choice, such as the Muon optimiser~\cite{muon} used for the clustering audio projector, across all stages. We leave a dedicated study of the research harness to future work.

%=====================================================================
\section{Conclusion}
\label{sec:conclusion}
%=====================================================================

We presented \modelnano{} and \modelsmall{}, omni-modal embedding models that retain the exact model architecture and the multilingual text and visual document retrieval performance of \texttt{v5-omni} while increasing its five-benchmark mean by 5.3 and 3.3 points. They result from staged continued training per task, from modality projectors to encoder LoRAs to the text task LoRA, mitigating forgetting while an automated research harness tuned dataset mixtures and hyperparameters and integrated synthetic dense captioning, document-selective self-distillation, supervised and label-anchored contrastive objectives and synthetic rendered-text generation. Future work includes a dedicated study of the research harness, scale-specific tuning for \modelsmall{}, adapting the retrieval text LoRA without visual document regression, and audio-encoder adaptation that transfers to larger training budgets.

\bibliographystyle{ACM-Reference-Format}
\bibliography{refs}

%=====================================================================
\twocolumn[\section*{Appendix}\bigskip]
\appendix
%=====================================================================

\section{Hyperparameter Configurations}
\label{app:hparams}

For the 20 stages in Phases~1--3, the learning rates, loss weights, data-sampling exponents and regularisers in Table~\ref{tab:hparams} were selected by the automated research harness on \prednano{} (Section~\ref{sec:proxy}) and applied identically to \modelnano{} and \modelsmall{}. Unless specified otherwise in Table~\ref{tab:hparams}, these stages use AdamW (weight decay 0.01), gradient norm clipping at 1.0, linear learning-rate warm-up over 100 to 600 steps followed by cosine decay, gradient caching~\cite{gradcache}, Global Orthogonal Regularisation ($\mathcal{L}_{\mathrm{GOR}}$, weight 1.0), up to four mined hard negatives per anchor on paired alignment corpora (disabled by the harness in Phase~1 retrieval vision and classification stages, where mined negatives gave no proxy gain while adding encoding cost), and a maximum text sequence length of 4,096 tokens. Image resolution is capped at 1.3 megapixels, audio duration at 30 seconds at 16\,kHz, and video inputs are sampled at 2 frames per second (up to 32 frames). Whereas most stages train for 4,000 release steps (2,000 in development), the harness doubled the budget to 8,000 steps (4,000 in development) in two stages: classification vision-projector training, where reshaping visual features from \texttt{v5-omni}'s weak zero-shot baseline gained +2.0 three-seed proxy points, and Phase~2 text-matching audio (projector + encoder) training, which barely cleared the +0.5-point gate at 2,000 steps with loss still falling (+0.3 proxy points before SpecAugment).

\begin{table*}[t]
\caption{Per-stage peak learning rates (P: projector, E: encoder LoRA, T: text LoRA) and objectives for \modelnano{} and \modelsmall{} (defaults: $\tau = 0.02$, 4,000 steps).}
\label{tab:hparams}
\small
\begin{tabular}{@{}llp{3.5cm}p{8.4cm}@{}}
\toprule
Task & Stage & LR & Objective and regularisation \\
\midrule
Retrieval & Proj.\ vision & P 3e-5 & InfoNCE (in-batch negatives only), output self-distillation $\mathcal{L}_{\mathrm{anchor}}$ (weight 64) on image batches \\
 & Proj.\ + enc.\ vision & P 1e-4, E 3e-5 & InfoNCE, document-selective $\mathcal{L}_{\mathrm{anchor}}$ (weight 128 on document batches, 0 otherwise) \\
 & Proj.\ audio & P 1e-3 & InfoNCE \\
 & Proj.\ + enc.\ audio & E 1e-5 & InfoNCE, SpecAugment (2 frequency masks of width 40, 2 time masks of 20\% ratio) \\
\midrule
Text matching & Proj.\ vision & P 1e-3 & InfoNCE, projector weight decay 1.0 \\
 & Proj.\ + enc.\ vision & P 3e-4, E 1e-4 & InfoNCE (including synthetic rendered caption images) \\
 & Proj.\ audio & P 3e-3 & InfoNCE, projector weight decay 1.0 \\
 & Proj.\ + enc.\ audio & P 3e-3, E 1e-5 & InfoNCE (8,000 steps), SpecAugment (2 frequency masks of width 13, 2 time masks of 5\% ratio) \\
 & Full model & T 1e-5, P 1e-3 / 3e-5, E 3e-4 / 1e-5 (vision / audio) & InfoNCE ($\tau = 0.04$) with text self-distillation (weight 10) and rendered-text cross-modal distillation (weight 6), post-training scaling of the text-LoRA update by 3.0 \\
\midrule
Clustering & Proj.\ vision & P 1e-5 & InfoNCE \\
 & Proj.\ + enc.\ vision & P 3e-5, E 1e-5 & InfoNCE \\
 & Proj.\ audio & P 3.5e-4 (Muon) & InfoNCE \\
 & Proj.\ + enc.\ audio & P 1e-4, E 2e-6 & InfoNCE \\
 & Full model & T 1e-5, audio P 1.5e-4, audio E 1e-5 & CoSENT ($\tau = 0.05$) with text self-distillation (weight 100), post-training linear interpolation retaining 0.25 of the text-LoRA update \\
\midrule
Classification & Proj.\ vision & P 1e-3 & InfoNCE on media--caption batches, SupCon ($\tau = 0.1$) and label-anchored contrastive loss ($\tau = 0.01$) on class-labelled batches (8,000 steps) \\
 & Proj.\ + enc.\ vision & P 1e-4, E 3e-5 & InfoNCE on media--caption batches, SupCon and label-anchored contrastive loss on class-labelled batches (4,000 steps) \\
 & Proj.\ audio & P 3e-3 & InfoNCE, single symmetric prefix across paired inputs \\
 & Proj.\ + enc.\ audio & E 2e-4 & InfoNCE \\
 & Full model & T 2e-4, P 1e-4 / 3e-5, E 1e-5 / 1e-5 (vision / audio) & SupCon and label-anchored contrastive loss with text self-distillation (weight 1), uniform weight average across three random seeds \\
\midrule
Clustering$^{*}$ & Vision output & 1.5e-4 / 6e-5 & 360 steps, retain 360 / 180. Video loss weight 0.35 / 1.0, anchor weight 1.5 / 4.0, peak penalty 0.10 / 0.50. \\
Classification$^{*}$ & Vision output & 9e-5 & 300 steps, retain 60 / 150. Similarity distillation weight 0.25, anchor weight 2.0, peak penalty 0.25. \\
\bottomrule
\end{tabular}
\par\smallskip
\begin{minipage}{0.95\textwidth}
\footnotesize
$^{*}$ We chose these two configurations manually outside the research harness. Paired values in the starred rows are for \texttt{nano} and \texttt{small}, respectively. Each update started from the assembled model after Phase~3 and trained only the final weight matrix of one vision projector. Both used AdamW with a constant learning rate, zero weight decay and seed 42.

\smallskip
\textbf{Sampling and objectives.} Each labelled batch contained two examples from each of eight categories. We used a hinge loss with a cosine similarity margin of 0.10 between positive and negative pairs. For clustering, we sampled one image dataset per step from ImageNet-Dog15, CIFAR-10, CIFAR-100 and Tiny ImageNet with relative weights 5, 1, 2 and 2. Each step also included a batch of Music-AVQA clips grouped by instrument. For classification, we sampled FGVC Aircraft, Stanford Cars and DTD with relative weights 3, 4 and 4 and penalised the mean absolute difference in cross-category similarities from those of the frozen retrieval adapter.

\smallskip
\textbf{Anchoring and checkpoint selection.} We penalised the mean cosine distance to the pre-update embeddings plus the peak penalty times the maximum distance in each anchor batch. Clustering used separate batches of eight images and eight image--question pairs. Classification used 16 images. We selected checkpoints on examples held out from the source training splits, using nearest-neighbour accuracy and anchor stability. We evaluated steps 60, 180 and 360 for clustering and 60, 150 and 300 for classification.
\end{minipage}
\end{table*}

\section{Research-Harness Design Comparisons}
\label{app:further}

All comparisons in this appendix come from research-harness development runs on \prednano{} evaluated on each stage's proxy benchmark (in points). Table~\ref{tab:changes} lists the incremental gains of accepted stage modifications, followed by the comparisons motivating Section~\ref{sec:techniques}.

\begin{table}[t]
\caption{Incremental proxy gains ($\Delta$, points) over each stage's preceding configuration ($^{\ast}$3-seed weight average).}
\label{tab:changes}
\footnotesize
\setlength{\tabcolsep}{2.4pt}
\begin{tabular}{@{}llrc@{}}
\toprule
Stage & Modification & $\Delta$ & Seeds \\
\midrule
\multicolumn{4}{@{}l}{\emph{Retrieval}}\\
Proj.\ vision & document data, hyperparameter tuning & +2.4 & 1 \\
Proj.\ + enc.\ vision & document-selective $\mathcal{L}_{\mathrm{anchor}}$~\cite{lwf} & +3.5 & 3 \\
Proj.\ + enc.\ audio & strong SpecAugment masking~\cite{specaugment} & +0.8 & 3 \\
\midrule
\multicolumn{4}{@{}l}{\emph{Text matching}}\\
Proj.\ audio & dense-caption-only audio subset & +12.8 & 3 \\
Proj.\ vision & symmetric prefix, optimiser tuning & +3.8 & 3 \\
Proj.\ + enc.\ vision & synthetic rendered caption images & +2.8 & 3 \\
Proj.\ + enc.\ audio & encoder LoRA, light SpecAugment & +1.2 & 3 \\
Full model & synthetic rendered sentence images & +2.5 & 3 \\
Full model & cross-modal distillation~\cite{sbertdistill} & +0.9 & 3 \\
Full model & non-Latin script text rendering & +0.6 & 3 \\
\midrule
\multicolumn{4}{@{}l}{\emph{Clustering}}\\
Proj.\ vision & hyperparameter tuning & +3.0 & 1 \\
Proj.\ audio & LR tuning, Muon optimiser~\cite{muon} & +2.3 & 1, 3 \\
Proj.\ + enc.\ vision & encoder LoRA, hyperparameter tuning & +0.6 & 3 \\
Full model & 25\% text-LoRA interpolation~\cite{wiseft} & +0.6 & 3 \\
\midrule
\multicolumn{4}{@{}l}{\emph{Classification}}\\
Proj.\ vision & class-labelled data \& losses~\cite{supcon,labelanchored} & +11.6 & 3 \\
Proj.\ audio & LR tuning, single symmetric prefix & +14.2 & 1, 3 \\
Proj.\ + enc.\ vision & encoder LoRA, label-supervised loss & +2.9 & 3 \\
Full model & 3-seed uniform weight average~\cite{modelsoups} & +1.1 & 3$^{\ast}$ \\
\bottomrule
\end{tabular}
\end{table}

In Phase~2 audio (projector + encoder) training, optimal SpecAugment strength varies by task within 1.8 proxy points: strong masking helps retrieval, light masking helps text matching, and unmasked training works best for classification (Table~\ref{tab:specaug}). For Phase~3 weight-space regularisation, 3-seed uniform weight averaging lifted classification from 60.6 to 61.7 on the initial seed trio, though an independent 3-seed check scored 60.1 (61.2 across six seeds) and averaging gave no gain in text matching or clustering, making it our least consistent regulariser. By contrast, retaining 25\% of the Phase~3 clustering text-LoRA update via linear interpolation improved the 3-seed proxy mean from 57.6 to 58.1 (outperforming 50\% interpolation and L2-SP). Finally, in Phase~2 retrieval vision training, sampling corpora proportionally to $N^{0.5}$ scored 59.4 (59.1 over three seeds vs.\ 57.5 baseline), outperforming $N^{0.25}$ (58.7) and $N^{1.0}$ (57.8).

\begin{table}[t]
\caption{SpecAugment proxy scores (points, seeds in parentheses) in Phase~2 audio training.}
\label{tab:specaug}
\small
\begin{tabular}{@{}lccc@{}}
\toprule
Masking policy & Retrieval & Text matching & Classification \\
\midrule
none & 68.2 (2) & 81.7 (3) & \textbf{39.7} (1) \\
light & 68.1 (2) & \textbf{82.3} (3) & 38.8 (2) \\
medium & 68.4 (2) & 81.3 (1) & 39.0 (1) \\
strong & \textbf{68.6} (3) & 80.5 (1) & 38.4 (1) \\
\bottomrule
\end{tabular}
\end{table}

\section{Per-Task-Type Breakdown}
\label{app:types}

Table~\ref{tab:types} disaggregates full-benchmark scores by task category (MTEB, MIEB, MAEB and MVEB) and input modality (MMEB-V3), using column abbreviations EG2 (EmbeddingGemma~2), Q3 (Qwen3-Embedding-0.6B), LCO3/7 (LCO-Embedding-Omni-3B/7B), Bi (BidirLM-Omni-2.5B-Embedding), e5 (e5-omni-7B), Ov (Ovis-Omni-Embedding-3B), QV (Qwen3-VL-Embedding-2B) and N1/8 (Nemotron-3.5-Embed-1B/8B). Both \texttt{v5.1-omni} models improve over \texttt{v5-omni} on all six video categories. On MTEB, the largest decline is in multilabel classification (five tasks, $-$3.4 on \texttt{nano} and $-$2.9 on \texttt{small}). Reproduced scores differ from published figures by 1.1--4.5 points in the following comparisons (Ov scored 61.1/66.3/57.4 vs.\ 57.3/61.8/58.5 on MAEB/MVEB/MMEB-V3, N1/N8: 72.3/76.9 vs.\ 71.0/75.5 on MTEB retrieval, QV: 52.9 on the 179 non-audio MMEB-V3 tasks, and LCO7 MMEB-V3 is 3.0 above the TIGER-Lab reproduction on 187 shared tasks, mainly due to six long-document tasks).

\noindent\textbf{Score sources.} We use the MTEB results repository for both Jina versions on all four MTEB suites, with the AVE correction below for \texttt{v5-omni}. For external models, we use repository scores for EG2, Q3 and Bi on multilingual MTEB and for EG2, Bi, LCO3, LCO7 and e5 on MAEB. We evaluate the remaining pairs ourselves, including MVEB because earlier AVE results used a smaller training pool.

\noindent\textbf{Matched task definitions.} Earlier AVE evaluations trained the linear classifier on 2,048 examples covering 21 of 28 classes. We use all 3,312 training examples and all 28 classes. For Clotho text-to-audio retrieval, we use all 5,585 queries, including 905 blank queries omitted in earlier runs. Both Jina versions already used the full Clotho split, and \texttt{v5.1-omni} used the full AVE pool. The table compares earlier evaluations with the scores reported here. Changes in the five-benchmark mean also reflect the switch to repository scores on MTEB and MAEB.

\begin{center}
\footnotesize
\setlength{\tabcolsep}{3.2pt}
\begin{tabular}{@{}lrrrrrr@{}}
\toprule
 & \multicolumn{2}{c}{AVE} & \multicolumn{2}{c}{Clotho} & \multicolumn{2}{c}{Mean} \\
\cmidrule(lr){2-3}\cmidrule(lr){4-5}\cmidrule(lr){6-7}
Model & Earlier & Here & Earlier & Here & Earlier & Here \\
\midrule
v5 nano & 56.5 & 87.6 & 26.1 & 26.1 & 47.7 & 48.0 \\
v5 small & 59.8 & 90.6 & 23.8 & 23.8 & 52.7 & 52.9 \\
EG2 & 58.4 & 90.2 & 12.6 & 10.7 & 52.9 & 53.4 \\
Bi & 60.4 & 90.4 & 15.0 & 12.0 & 52.4 & 52.7 \\
LCO3 & 58.5 & 92.7 & 43.3 & 32.7 & 54.2 & 54.4 \\
Ov & 60.1 & 94.2 & 51.6 & 40.9 & 60.9 & 61.2 \\
LCO7 & 60.1 & 93.8 & 43.4 & 33.9 & 56.1 & 56.4 \\
e5 & 58.6 & 89.7 & 50.5 & 42.5 & 54.9 & 55.1 \\
\bottomrule
\end{tabular}
\end{center}

\begin{table*}[t]
\caption{Task adapters and mean scores by task type for MTEB, MIEB, MAEB and MVEB, and by input category for MMEB-V3. The two adapter columns apply to both model sizes. $n$ denotes the number of tasks. Bold marks the highest score in each row.}
\label{tab:types}
\footnotesize
\setlength{\tabcolsep}{2.8pt}
\centering
\begin{tabular}[t]{lrccrrrrrrrrrrrrrrr}
\toprule
 & & \multicolumn{2}{c}{Adapter} & \multicolumn{2}{c}{nano} & \multicolumn{2}{c}{small} & & & & & & & & & & \\
\cmidrule(lr){3-4}\cmidrule(lr){5-6}\cmidrule(lr){7-8}
Task type & $n$ & \multicolumn{1}{c}{v5} & \multicolumn{1}{c}{v5.1} & v5 & v5.1 & v5 & v5.1 & EG2 & Q3 & LCO3 & LCO7 & Bi & e5 & Ov & QV & N1 & N8 \\
\midrule
\multicolumn{18}{l}{\textbf{MTEB(Multilingual, v2)}} \\
Classification & 43 & Classification & Classification & 69.2 & 69.1 & 71.3 & \textbf{71.7} & 62.3 & 66.8 & 59.2 & 62.0 & 65.9 & 59.5 & 59.9 & 60.3 & 51.7 & 61.2 \\
Retrieval & 18 & Retrieval & Retrieval & 63.3 & 63.3 & 64.9 & 64.9 & 60.6 & 64.6 & 52.1 & 54.7 & 61.0 & 62.2 & 64.0 & 66.5 & 72.3 & \textbf{76.9} \\
STS & 16 & Text matching & Text matching & 78.2 & 78.5 & 78.8 & \textbf{79.2} & 73.9 & 76.2 & 72.0 & 73.5 & 75.7 & 69.8 & 71.2 & 74.2 & 70.1 & 75.0 \\
Clustering & 16 & Clustering & Clustering & 52.7 & 52.6 & 53.4 & \textbf{53.6} & 47.6 & 52.3 & 43.9 & 44.4 & 51.5 & 43.6 & 49.6 & 52.5 & 41.6 & 42.6 \\
Bitext mining & 13 & Text matching & Text matching & 67.7 & 68.7 & 69.7 & 70.3 & 65.5 & 72.2 & 61.2 & 64.8 & \textbf{72.3} & 61.4 & 63.0 & 69.5 & 61.2 & 72.2 \\
Pair classification & 11 & Text matching & Text matching & 81.9 & 81.8 & 82.9 & 82.8 & 78.7 & 80.8 & 82.8 & \textbf{84.5} & 80.7 & 76.6 & 78.7 & 78.4 & 74.9 & 79.2 \\
Reranking & 6 & Retrieval & Retrieval & 64.6 & 64.7 & 65.7 & 65.6 & 62.3 & 61.4 & 60.6 & 62.1 & 64.7 & 63.3 & 64.9 & 63.7 & 65.7 & \textbf{68.6} \\
Multilabel classification & 5 & Classification & Classification & 41.3 & 37.9 & \textbf{42.0} & 39.1 & 25.2 & 24.6 & 20.7 & 20.6 & 26.5 & 20.4 & 23.5 & 23.6 & 20.1 & 22.6 \\
Instruction reranking & 3 & Retrieval & Retrieval & 0.0 & -0.2 & 1.3 & 1.4 & -0.6 & 5.1 & 3.9 & 3.1 & 1.0 & 0.6 & \textbf{9.3} & 3.3 & 1.2 & 7.1 \\
\textit{All tasks} & 131 & -- & -- & 65.5 & 65.5 & 67.0 & \textbf{67.1} & 60.5 & 64.3 & 57.4 & 59.5 & 63.5 & 58.1 & 60.2 & 61.8 & 56.7 & 63.0 \\
\midrule
\multicolumn{18}{l}{\textbf{MIEB}} \\
Retrieval & 45 & Retrieval & Retrieval & 30.7 & 37.0 & 37.9 & 38.9 & 43.0 & -- & 40.5 & 42.3 & 31.2 & 44.6 & 43.6 & \textbf{45.1} & 26.8 & 39.8 \\
Multilingual retrieval & 3 & Retrieval & Retrieval & 44.3 & 60.6 & 62.8 & 65.0 & 67.7 & -- & 62.0 & 68.7 & 64.7 & \textbf{73.2} & 65.2 & 64.5 & 31.7 & 70.7 \\
Zero-shot classification & 23 & Retrieval & Retrieval & 40.5 & 52.7 & 63.0 & 63.3 & 64.9 & -- & 68.4 & \textbf{71.2} & 60.6 & 62.3 & 59.3 & 55.5 & 24.3 & 49.9 \\
Linear-probe classification & 22 & Retrieval & Classification & 66.6 & 72.9 & 75.3 & \textbf{80.3} & 78.0 & -- & 78.8 & 79.9 & 79.4 & 74.6 & 76.2 & 74.1 & 41.2 & 66.5 \\
Clustering & 5 & Text matching & Clustering & 72.3 & 79.1 & \textbf{86.0} & 85.8 & 83.1 & -- & 81.1 & 83.5 & 79.4 & 78.3 & 81.8 & 74.6 & 34.1 & 65.4 \\
Document understanding & 10 & Retrieval & Retrieval & 79.2 & 78.9 & 79.3 & 80.0 & 72.5 & -- & 78.5 & 80.2 & 69.7 & \textbf{87.4} & 85.1 & 84.3 & 86.1 & 86.8 \\
Compositionality & 7 & Clustering & Text matching & 33.6 & 44.3 & 46.1 & 47.0 & 47.3 & -- & 53.2 & \textbf{54.7} & 52.3 & 47.9 & 47.9 & 47.4 & 27.6 & 36.9 \\
Vision-centric QA & 6 & Retrieval & Clustering & 47.9 & 50.5 & 53.4 & 52.7 & 49.0 & -- & 66.3 & 68.9 & 51.4 & 65.4 & 66.3 & \textbf{71.7} & 43.2 & 56.9 \\
Visual STS (English) & 7 & Text matching & Text matching & 75.9 & 87.2 & 81.7 & \textbf{89.2} & 77.0 & -- & 84.5 & 85.1 & 68.5 & 79.4 & 81.6 & 80.7 & 75.1 & 75.8 \\
Visual STS (multilingual) & 2 & Text matching & Text matching & 54.0 & 64.7 & 65.1 & 79.6 & 71.0 & -- & 79.6 & \textbf{81.8} & 45.7 & 76.6 & 76.8 & 71.3 & 64.5 & 70.4 \\
\textit{All tasks} & 130 & -- & -- & 47.9 & 55.4 & 58.2 & 60.2 & 60.0 & -- & 61.7 & \textbf{63.7} & 54.4 & 61.6 & 60.9 & 60.1 & 37.7 & 54.5 \\
\bottomrule
\end{tabular}

\medskip

\begin{tabular}[t]{lrccrrrrrrrrrrr}
\toprule
 & & \multicolumn{2}{c}{Adapter} & \multicolumn{2}{c}{nano} & \multicolumn{2}{c}{small} & & & & & & \\
\cmidrule(lr){3-4}\cmidrule(lr){5-6}\cmidrule(lr){7-8}
Task type & $n$ & \multicolumn{1}{c}{v5} & \multicolumn{1}{c}{v5.1} & v5 & v5.1 & v5 & v5.1 & EG2 & LCO3 & LCO7 & Bi & e5 & Ov \\
\midrule
\multicolumn{14}{l}{\textbf{MAEB}} \\
Classification & 11 & Retrieval & Retrieval & 51.3 & 54.6 & 52.0 & 56.4 & 52.3 & 54.5 & 56.2 & 59.8 & 52.2 & \textbf{60.7} \\
Retrieval & 9 & Retrieval & Retrieval & 50.0 & 54.8 & 49.8 & 56.6 & 53.0 & 54.5 & 55.2 & 47.5 & 56.1 & \textbf{63.3} \\
Clustering & 3 & Clustering & Clustering & 6.0 & 8.8 & 6.1 & 10.5 & 2.7 & 1.3 & 1.7 & 6.2 & 1.8 & \textbf{29.8} \\
Pair classification & 3 & Retrieval & Text matching & 65.6 & 66.7 & 65.4 & 67.9 & 67.5 & 66.7 & 67.3 & 66.7 & 65.5 & \textbf{70.6} \\
Zero-shot classification & 2 & Retrieval & Text matching & 60.3 & \textbf{71.5} & 62.2 & 67.9 & 55.4 & 62.2 & 64.5 & 65.8 & 68.8 & 64.9 \\
Multilabel classification & 1 & Retrieval & Retrieval & 70.8 & 73.1 & 69.3 & 71.4 & 38.8 & 74.1 & 75.7 & 60.9 & 68.8 & \textbf{79.0} \\
Reranking & 1 & Retrieval & Clustering & 83.2 & 80.4 & 84.4 & 81.4 & 66.5 & 75.4 & 78.7 & 74.8 & \textbf{86.7} & 85.5 \\
\textit{All tasks} & 30 & -- & -- & 50.1 & 53.9 & 50.4 & 55.1 & 49.3 & 52.3 & 53.5 & 52.4 & 52.5 & \textbf{61.1} \\
\midrule
\multicolumn{14}{l}{\textbf{MVEB}} \\
Retrieval & 10 & Retrieval & Retrieval & 27.7 & 41.2 & 38.5 & 47.8 & 53.1 & 53.2 & 57.4 & 45.7 & 58.2 & \textbf{62.4} \\
Classification & 6 & Retrieval & Classification & 50.4 & 60.9 & 57.5 & 68.5 & 61.0 & 61.2 & 64.5 & 66.2 & 59.5 & \textbf{73.5} \\
Clustering & 2 & Clustering & Clustering & 15.0 & 24.8 & 18.2 & 24.8 & 21.5 & 28.3 & 27.6 & 16.3 & 20.8 & \textbf{37.4} \\
Pair classification & 2 & Text matching & Text matching & 60.5 & 80.3 & 79.9 & 81.7 & 74.4 & 81.0 & 79.7 & 78.1 & 77.3 & \textbf{91.7} \\
Zero-shot classification & 2 & Retrieval & Text matching & 43.4 & 51.6 & 51.7 & 57.5 & 53.4 & 53.6 & 55.5 & 53.9 & 49.3 & \textbf{68.0} \\
Video-centric QA & 1 & Retrieval & Retrieval & 45.2 & 49.0 & 46.6 & 52.8 & 60.4 & 54.0 & 57.4 & 55.4 & 43.0 & \textbf{64.2} \\
\textit{All tasks} & 23 & -- & -- & 37.5 & 49.5 & 46.8 & 55.2 & 54.6 & 55.6 & 58.4 & 52.5 & 55.5 & \textbf{66.3} \\
\midrule
\multicolumn{14}{l}{\textbf{MMEB-V3 (by input category)}} \\
Text & 53 & Retrieval & Retrieval & 42.6 & 42.6 & 43.3 & 43.3 & 37.7 & 38.1 & 40.7 & 43.1 & 29.9 & \textbf{47.1} \\
Image & 37 & Retrieval & Retrieval & 31.7 & 42.3 & 41.2 & 43.1 & 53.4 & 55.6 & 58.1 & 41.7 & 70.0 & \textbf{76.4} \\
Visual document & 24 & Retrieval & Retrieval & 72.4 & 72.5 & 71.9 & 73.1 & 68.2 & 72.0 & 73.6 & 61.9 & \textbf{79.6} & 77.9 \\
Video & 18 & Retrieval & Retrieval & 28.7 & 37.0 & 37.4 & 41.1 & 44.7 & 48.5 & 49.4 & 41.4 & 44.9 & \textbf{58.7} \\
Audio & 11 & Retrieval & Retrieval & 33.1 & 36.0 & 34.1 & 36.2 & 23.7 & 42.8 & 45.6 & 26.2 & 43.5 & \textbf{47.4} \\
Tool & 35 & Retrieval & Retrieval & 29.6 & 29.6 & 32.2 & 31.9 & 28.6 & 30.4 & 29.8 & 29.8 & 38.6 & \textbf{47.7} \\
GUI & 8 & Retrieval & Retrieval & 27.0 & 31.4 & 23.7 & 30.5 & 31.7 & 31.3 & 31.8 & 32.5 & 35.7 & \textbf{42.8} \\
Memory & 4 & Retrieval & Retrieval & 28.0 & 28.0 & \textbf{30.4} & 30.3 & 28.3 & 29.9 & 29.4 & 23.7 & 29.2 & 30.2 \\
\textit{All tasks} & 190 & Retrieval & Retrieval & 39.0 & 42.2 & 42.3 & 43.5 & 42.3 & 45.2 & 46.7 & 40.8 & 48.0 & \textbf{57.4} \\
\bottomrule
\end{tabular}

\medskip
\begin{minipage}{0.98\textwidth}
\textbf{Adapter assignments.} We use the published \texttt{v5-omni} and submitted \texttt{v5.1-omni} adapter assignments, so gains can reflect both training and adapter choice. The adapter determines how the model embeds the inputs. The benchmark determines how it scores the embeddings. In \texttt{v5.1-omni}, zero-shot audio and video classification use the text matching adapter to match each input to a candidate label in text form. We use the clustering adapter for all clustering tasks across text, image, audio and video. The benchmark clusters these embeddings without access to the class labels of individual examples. We use the clustering adapter for GTZAN audio reranking because relevance is determined exclusively by shared musical genre, favouring embeddings in which clips of the same genre cluster together.
\end{minipage}
\end{table*}

\clearpage
\onecolumn
\section{Full Per-Task Results}
\label{app:pertask}

Tables~\ref{tab:pertask-mteb}--\ref{tab:pertask-mmeb} list the score of every model in Table~\ref{tab:main} on every task of the five benchmarks (adapter selection as in Section~\ref{sec:eval}, with ``--'' marking tasks a model cannot embed), and each \textit{All tasks} row reproduces the corresponding Table~\ref{tab:main} entry.

\input{pertask}

\end{document}

%% file: pertask.tex
{\scriptsize
\setlength{\tabcolsep}{2.5pt}
\begin{longtable}{@{}lrrrrrrrrrrrrrr@{}}
\caption{Per-task scores on MTEB(Multilingual, v2) (131 tasks, in points), grouped by task type. Bold marks row maxima.}\label{tab:pertask-mteb}\\
\toprule
 & \multicolumn{2}{c}{nano} & \multicolumn{2}{c}{small} & & & & & & & & & & \\
\cmidrule(lr){2-3}\cmidrule(lr){4-5}
Task & v5 & v5.1 & v5 & v5.1 & EG2 & Q3 & LCO3 & LCO7 & Bi & e5 & Ov & QV & N1 & N8 \\
\midrule
\endfirsthead
\toprule
 & \multicolumn{2}{c}{nano} & \multicolumn{2}{c}{small} & & & & & & & & & & \\
\cmidrule(lr){2-3}\cmidrule(lr){4-5}
Task & v5 & v5.1 & v5 & v5.1 & EG2 & Q3 & LCO3 & LCO7 & Bi & e5 & Ov & QV & N1 & N8 \\
\midrule
\endhead
\bottomrule
\endfoot
\multicolumn{15}{@{}l}{\textit{BitextMining}} \\
BibleNLPBitextMining & 12.5 & 13.5 & 13.6 & 14.5 & 12.3 & \textbf{21.2} & 9.6 & 11.3 & 16.6 & 5.1 & 9.3 & 15.6 & 12.7 & 16.6 \\
BornholmBitextMining & 77.1 & 77.7 & \textbf{78.0} & 77.9 & 49.5 & 54.2 & 35.8 & 37.4 & 56.6 & 45.5 & 58.7 & 47.0 & 46.2 & 61.6 \\
BUCC.v2 & 98.6 & 98.6 & 98.7 & 98.7 & 98.5 & 98.4 & 98.7 & 98.8 & \textbf{99.0} & 98.4 & 98.8 & 98.6 & 98.8 & \textbf{99.0} \\
DiaBlaBitextMining & 83.9 & 84.2 & 84.8 & 85.0 & 81.8 & 80.9 & 85.4 & 87.2 & \textbf{88.1} & 81.9 & 84.9 & 84.0 & 77.4 & 86.7 \\
FloresBitextMining & 53.4 & 55.4 & 58.0 & 59.3 & 54.9 & 62.8 & 50.7 & 55.5 & 65.5 & 44.8 & 48.8 & 65.8 & 50.7 & \textbf{65.9} \\
IN22GenBitextMining & 71.7 & 72.6 & 74.9 & 75.4 & 73.6 & 75.8 & 64.3 & 71.6 & 77.8 & 72.0 & 65.5 & \textbf{78.0} & 60.0 & 71.9 \\
IndicGenBenchFloresBitextMining & 86.2 & 86.9 & 88.5 & 88.9 & 86.7 & \textbf{90.4} & 77.0 & 84.2 & 89.7 & 64.6 & 78.8 & 89.3 & 81.3 & 87.4 \\
\end{longtable}

\begin{longtable}{@{}lrrrrrrrrrrrrr@{}}
\caption{Per-task scores on MIEB (130 tasks, in points), grouped by task type. Bold marks row maxima.}\label{tab:pertask-mieb}\\
\toprule
 & \multicolumn{2}{c}{nano} & \multicolumn{2}{c}{small} & & & & & & & & & \\
\cmidrule(lr){2-3}\cmidrule(lr){4-5}
Task & v5 & v5.1 & v5 & v5.1 & EG2 & LCO3 & LCO7 & Bi & e5 & Ov & QV & N1 & N8 \\
\midrule
\endfirsthead
\toprule
 & \multicolumn{2}{c}{nano} & \multicolumn{2}{c}{small} & & & & & & & & & \\
\cmidrule(lr){2-3}\cmidrule(lr){4-5}
Task & v5 & v5.1 & v5 & v5.1 & EG2 & LCO3 & LCO7 & Bi & e5 & Ov & QV & N1 & N8 \\
\midrule
\endhead
\bottomrule
\endfoot
\multicolumn{14}{@{}l}{\textit{Any2AnyMultilingualRetrieval}} \\
WITT2IRetrieval & 40.4 & 48.5 & 51.6 & 55.6 & 63.2 & 56.9 & 63.5 & 50.0 & \textbf{63.6} & 51.9 & 52.6 & 28.1 & \textbf{63.6} \\
XFlickr30kCoT2IRetrieval & 55.7 & 76.4 & 81.1 & 80.2 & 78.2 & 76.7 & 81.3 & 80.1 & \textbf{87.3} & 82.5 & 81.1 & 41.4 & 80.3 \\
XM3600T2IRetrieval & 37.0 & 56.8 & 55.7 & 59.2 & 61.6 & 52.3 & 61.3 & 63.9 & \textbf{68.7} & 61.1 & 59.8 & 25.6 & 68.3 \\
\multicolumn{14}{@{}l}{\textit{Any2AnyRetrieval}} \\
BLINKIT2IRetrieval & 36.3 & 40.1 & 43.8 & 41.3 & 36.1 & 28.1 & 27.4 & 39.6 & \textbf{44.3} & 38.3 & 26.9 & 19.9 & 36.8 \\
BLINKIT2TRetrieval & 11.5 & 24.8 & 16.6 & 17.0 & 35.9 & 41.7 & 42.6 & 16.6 & 43.8 & \textbf{51.4} & 41.5 & 24.5 & 37.8 \\
CIRRIT2IRetrieval & 7.6 & 19.0 & 8.1 & 8.9 & 17.3 & 27.5 & 29.0 & 9.3 & 22.3 & \textbf{47.5} & 45.4 & 10.7 & 18.6 \\
\end{longtable}

\begin{longtable}{@{}lrrrrrrrrrr@{}}
\caption{Per-task scores on MAEB (30 tasks, in points), grouped by task type. Bold marks row maxima.}\label{tab:pertask-maeb}\\
\toprule
 & \multicolumn{2}{c}{nano} & \multicolumn{2}{c}{small} & & & & & & \\
\cmidrule(lr){2-3}\cmidrule(lr){4-5}
Task & v5 & v5.1 & v5 & v5.1 & EG2 & LCO3 & LCO7 & Bi & e5 & Ov \\
\midrule
\endfirsthead
\toprule
 & \multicolumn{2}{c}{nano} & \multicolumn{2}{c}{small} & & & & & & \\
\cmidrule(lr){2-3}\cmidrule(lr){4-5}
Task & v5 & v5.1 & v5 & v5.1 & EG2 & LCO3 & LCO7 & Bi & e5 & Ov \\
\midrule
\endhead
\bottomrule
\endfoot
\multicolumn{11}{@{}l}{\textit{Any2AnyRetrieval}} \\
ClothoT2ARetrieval & 26.1 & 34.5 & 23.8 & 31.9 & 10.7 & 32.7 & 33.9 & 12.0 & \textbf{42.5} & 40.9 \\
CommonVoiceMini21T2ARetrieval & 82.0 & 83.6 & 83.1 & 87.7 & 93.3 & 65.2 & 60.0 & 63.6 & 66.3 & \textbf{97.6} \\
FleursT2ARetrieval & 63.1 & 77.9 & 68.9 & 85.8 & \textbf{97.9} & 71.3 & 68.6 & 73.5 & 60.0 & 97.0 \\
GigaSpeechT2ARetrieval & 81.6 & 82.0 & 82.1 & 82.8 & 82.0 & 83.1 & \textbf{83.3} & 83.1 & 82.8 & 83.2 \\
JamAltArtistA2ARetrieval & 82.5 & 71.3 & 83.9 & 65.9 & 55.4 & 67.1 & 75.0 & 66.9 & \textbf{92.0} & 73.4 \\
JamAltLyricA2TRetrieval & 54.5 & 66.2 & 37.9 & 68.3 & 61.5 & 76.0 & 71.6 & 44.7 & 54.2 & \textbf{78.2} \\
MACST2ARetrieval & 13.7 & 14.2 & 14.5 & 14.2 & 6.6 & 22.6 & \textbf{29.8} & 8.4 & 29.3 & 24.4 \\
\end{longtable}

\begin{longtable}{@{}lrrrrrrrrrrr@{}}
\caption{Per-task scores on MVEB (23 tasks, in points), grouped by task type. Bold marks row maxima.}\label{tab:pertask-mveb}\\
\toprule
 & \multicolumn{2}{c}{nano} & \multicolumn{2}{c}{small} & & & & & & & \\
\cmidrule(lr){2-3}\cmidrule(lr){4-5}
Task & v5 & v5.1 & v5 & v5.1 & EG2 & LCO3 & LCO7 & Bi & e5 & Ov & QV \\
\midrule
\endfirsthead
\toprule
 & \multicolumn{2}{c}{nano} & \multicolumn{2}{c}{small} & & & & & & & \\
\cmidrule(lr){2-3}\cmidrule(lr){4-5}
Task & v5 & v5.1 & v5 & v5.1 & EG2 & LCO3 & LCO7 & Bi & e5 & Ov & QV \\
\midrule
\endhead
\bottomrule
\endfoot
\multicolumn{12}{@{}l}{\textit{Any2AnyRetrieval}} \\
ActivityNetCaptionsT2VRetrieval & 28.3 & 57.4 & 50.7 & 64.0 & 71.5 & 60.9 & 67.4 & 63.3 & 71.6 & \textbf{73.6} & 71.3 \\
AudioCapsAVVA2TRetrieval & 35.0 & 37.0 & 40.0 & 41.1 & 35.0 & 46.1 & 48.7 & 36.8 & 47.7 & \textbf{62.4} & -- \\
AudioCapsAVVT2ARetrieval & 17.7 & 34.4 & 22.8 & 29.9 & 31.8 & 48.5 & 56.2 & 22.3 & \textbf{67.1} & 64.7 & -- \\
AVMemeExamAT2VRetrieval & 14.5 & 27.2 & 19.6 & 32.8 & \textbf{62.8} & 53.1 & 55.9 & 39.2 & 41.6 & 56.7 & -- \\
MSVDT2VRetrieval & 58.7 & 79.4 & 75.9 & 81.4 & 84.1 & 78.5 & 79.1 & 81.9 & 82.3 & 84.6 & \textbf{86.9} \\
VALOR32KT2VARetrieval & 28.6 & 41.0 & 53.3 & 60.4 & 66.9 & 54.8 & 58.7 & 60.5 & 71.8 & \textbf{73.7} & -- \\
VATEXV2ARetrieval & 9.5 & 23.0 & 13.5 & 27.3 & 31.1 & 36.4 & 40.1 & 22.0 & 39.1 & \textbf{41.4} & -- \\
\end{longtable}

\begin{longtable}{@{}lrrrrrrrrrrr@{}}
\caption{Per-task scores on MMEB-V3 (190 tasks, in points), grouped by task type. Bold marks row maxima.}\label{tab:pertask-mmeb}\\
\toprule
 & \multicolumn{2}{c}{nano} & \multicolumn{2}{c}{small} & & & & & & & \\
\cmidrule(lr){2-3}\cmidrule(lr){4-5}
Task & v5 & v5.1 & v5 & v5.1 & EG2 & LCO3 & LCO7 & Bi & e5 & Ov & QV \\
\midrule
\endfirsthead
\toprule
 & \multicolumn{2}{c}{nano} & \multicolumn{2}{c}{small} & & & & & & & \\
\cmidrule(lr){2-3}\cmidrule(lr){4-5}
Task & v5 & v5.1 & v5 & v5.1 & EG2 & LCO3 & LCO7 & Bi & e5 & Ov & QV \\
\midrule
\endhead
\bottomrule
\endfoot
\multicolumn{12}{@{}l}{\textit{Text: BRIGHT}} \\
aops & 0.7 & 0.7 & 1.4 & 1.4 & 1.2 & 2.7 & 2.3 & 2.2 & \textbf{3.8} & 3.5 & 1.9 \\
biology & 15.1 & 15.1 & 18.0 & 17.8 & 11.1 & 18.4 & \textbf{18.9} & 14.6 & 1.2 & 15.1 & 10.9 \\
earth\_science & 24.8 & 24.9 & 28.0 & 28.2 & 22.1 & 23.4 & 28.3 & 27.8 & 7.2 & \textbf{29.6} & 19.7 \\
economics & 11.7 & 11.6 & 15.5 & 15.5 & 10.0 & 14.6 & 14.9 & 16.0 & 4.7 & \textbf{19.6} & 10.2 \\
leetcode & 13.4 & 13.4 & 16.4 & 16.4 & 9.6 & 16.0 & 18.4 & 15.0 & \textbf{20.8} & 18.1 & 15.0 \\
pony & 3.0 & 3.0 & 3.5 & 3.5 & 0.8 & 2.5 & 2.3 & \textbf{9.4} & 1.3 & 2.1 & 5.1 \\
psychology & 19.8 & 19.6 & 18.9 & 18.7 & 10.5 & 20.8 & \textbf{22.9} & 21.3 & 6.5 & 20.6 & 15.8 \\
\end{longtable}

}